\documentclass{article}

\usepackage{PRIMEarxiv}
\usepackage[utf8]{inputenc} 
\usepackage[T1]{fontenc}    
\usepackage{hyperref}       
\usepackage{url}            
\usepackage{booktabs}       
\usepackage{amsfonts}       
\usepackage{nicefrac}       
\usepackage{microtype}      
\usepackage{algorithm}
\usepackage{algpseudocode}
\usepackage{pifont}         
\newcommand{\cmark}{\ding{51}} 
\newcommand{\xmark}{\ding{55}} 
\usepackage{lipsum}
\usepackage{fancyhdr}       
\usepackage{graphicx}       
\usepackage{amsmath}
\usepackage{amssymb}        
\usepackage{times}
\usepackage{multirow} 
\graphicspath{{media/}}     

\title{Monocular Vision-Based Flood Depth Assessment for Autonomous Aerial Search and Rescue: A Unified Segmentation and Depth Estimation Framework 
}

\author{
  Zarin Anjum Madhiha \\
  Dept. of Electrical and Electronic Engineering \\
  Brac University \\
  Dhaka 1212, Bangladesh\\
  \texttt{zarin.anjum.madhiha@g.bracu.ac.bd}
  \And
  Antar Mazumder \\
  Dept. of Mechanical Engineering \\
  Colorado School of Mines \\
  Golden, CO 80401, USA\\
  \texttt{antar\_mazumder@mines.edu} \\
  \And
  Amirul Islam \\
  Dept. of Electrical and Electronic Engineering \\
  Brac University \\
  Dhaka 1212, Bangladesh\\
  \texttt{amirul.islam@bracu.ac.bd} \\
  \And
  Md. Ashraful Alam \\
  Dept. of Computer Science and Engineering \\
  Brac University \\
  Dhaka 1212, Bangladesh\\
  \texttt{ashraful.alam@bracu.ac.bd} \\
} 

\begin{document}
\maketitle

\begin{abstract}

Autonomous aerial vehicles, such as drones, show great promise for search-and-rescue missions in flooded or waterlogged regions. However, they face a significant challenge in maintaining a healthy balance between drone payload and flight time. Advanced depth sensors, such as Light Detection and Ranging (LiDARs) and Red, Green, Blue plus Depth (RGB-D) cameras, can provide depth information about subjects of interest relative to flood levels, which can be crucial for autonomous rescue planning, prioritizing victims, and reconstructing the affected zone for planning simulations. Carrying these heavy sensors, however, drains batteries faster, reducing flight time and covering fewer areas in search and rescue operations. Moreover, the amount of data such sensors produce is computationally expensive to process, which makes three-dimensional (3D) object detection impractical in the time-critical scenarios that are common in flood-affected zones. In contrast, approaches that rely only on lightweight 2D cameras with onboard real-time detection algorithms consume less power and sustain longer flight times, but the absence of depth information hampers autonomous path planning, since the system cannot distinguish the relative heights of subjects of interest in order to prioritize rescue. In this paper, we address these gaps with a joint segmentation and 3D-mapping framework based on monocular depth estimation, which requires only the drone's image feed to recover the relative depth of victims and artifacts in flood-affected regions. Our pipeline, in parallel, segments four classes in 3D, such as flood, human, vehicle, and house, and computes per-class relative height statistics to support autonomous path planning in 3D space for search-and-rescue missions. For precise offline 3D maps, we use \textit{Roboflow Detection Transformer Segmentation (RF-DETR-Seg-Medium), which achieves the highest mask mAP@50–95 of 67.2\% (51.3\% on the human class)}, while the \textit{You Only Look Once Segmentation model (YOLO11l-seg) enables real-time onboard inference} for autonomous search-and-rescue decision-making. 
\end{abstract}


\section{Introduction}
Floods remain unarguably one of the most frequent natural disasters throughout human history. Beyond the debate over natural versus man-made causes, there is no doubt that they are among the most human-caused natural disasters to date. According to the United Nations Office for Disaster Risk Reduction, floods and similar water hazards resulted in roughly 45\% of the total disaster-causing annual deaths reported worldwide in the years 2020-2024 \cite{undrr_floods_2025}. Furthermore, a prior study shows that Asian regions accounted for almost 41\% of global flood occurrences during the three decades 1976-2005 \cite{singh2013flood}, and almost 76.9\% of global flood fatalities between 1951-2020 \cite{hamidifar2023spatiotemporal}. A particularly vulnerable region among these Asian countries is South Asia, comprising Bangladesh, India, and Pakistan \cite {singh2013flood}. Due to their geographical location within river basins and the significant number of rivers crisscrossing these countries, they experience floods almost every monsoon season. However, these are also among the most populous countries, with relatively weaker financial support for disaster management infrastructure. As a result, the majority of search-and-rescue efforts after a flood are conducted by people and watercraft, such as small local boats. But flooded or waterlogged regions pose significant challenges for search and rescue (SAR), as traditional ground rescue vehicles cannot access the affected areas. Even with medium- to large-sized watercraft, there may be zones with dense housing where access through them is often infeasible for first responders, who must therefore resort to small boats or rafts, which are extremely inefficient and are often associated with high mortality in similar disasters. In recent years, small aerial vehicles, such as drones, have shown notable potential for primary search and rescue \cite{gaur2023uav}, \cite{nehete2024object}, as they are not constrained by waterlogged ground, are fast, can cover large areas in minimal time, and even transport emergency supplies such as medicines to the affected population \cite{kumar2024utilizing}. This makes such platforms extremely useful for scanning a large affected area to identify the most vulnerable zones and detect victims in life-threatening conditions. However, existing autonomous drone-based search and rescue operations face a critical challenge in balancing flight time versus payload constraints. As discussed in Section~\ref {sec:rw}, this caused a dichotomy where drones with advanced depth sensors show reduced flight time, as such sensors weigh more. On the other hand, drones with simple 2D cameras can fly longer but lack depth estimation, which is critical for prioritizing victims in waterlogged zones. 

\subsection{Related Work}
\label{sec:rw}
Most aerial drone-based search and area analysis approaches in flooded, waterlogged, or similar disaster areas use three-dimensional (3D) depth sensors, such as Light Detection and Ranging (LiDARs) and depth cameras, or Infrared Radiation (IR) cameras, or 2D sensors, such as thermal cameras or regular 2D monocular cameras\cite{lyu2023unmanned}. For example, an early notable work used a LiDAR sensor stream fused with an IR camera to locate humans in disaster areas \cite{lee2016drone}. In \cite{roman2025uav}, the authors used a DJI Zenmuse L2 LiDAR to inspect flood areas and reconstruct the affected scene in 3D. In \cite{illahi2022development}, LiDAR sensors, Global Positioning System (GPS) systems, and image processing were used to locate and map people in flooded areas. In \cite{lyu2023unmanned}, the authors reported that depth cameras enhanced environmental perception in Unmanned Aerial Vehicle (UAV) operations, particularly for victim detection in a rescue region. They proposed a design that uses RGB-D cameras with stereoscopic capability to monitor floods in open settings \cite{jan2022real}. The authors of \cite{cheong2023infrared} constructed an image-based dataset using an Forward-Looking Infrared (FLIR) M232 IR camera for remote target detection in a rescue environment. The researchers implemented a single Near-Infrared Radiation (NIR) camera on a fully autonomous UAV for SAR operations \cite{lee2016drone}. Despite the metric-scale 3D reconstruction these sensors provide, they are rarely used in real-time applications and consume more power than 2D cameras, reducing flight time. For instance, a LiDAR unit alone can draw several times as much power as a compact Red, Green, and Blue (RGB) camera. This difference directly cuts into the limited battery budget of small SAR-class UAVs.

Compared to 3D sensors, 2D cameras are less power-hungry and lighter as payloads, facilitating longer flight times, and are better suited for real-time search-and-rescue missions. For instance, in \cite{munawar2021application}, the authors applied a Haar cascade classifier and a custom neural network to classify flooded regions, achieving an accuracy above 90\%. Another study introduced a Pyramid Scene Parsing Network (PSPNet) + Residual Network (152 layers) (ResNet152) architecture to segment flooded areas in 2D drone images of flood-affected scenes, achieving a Mean Intersection over Union (mIoU) of approximately 56\% \cite{hernandez2022flood}. In \cite{mulcahy2022aerial}, the authors presented a 2D image dataset to implement various deep learning-based computer vision techniques. Four state-of-the-art object detectors: Faster Region-based Convolutional Neural Network (R-CNN), RetinaNet, EfficientDet, and You Only Look Once version 5 (YOLOv5) were evaluated on their\cite{mulcahy2022aerial} dataset to determine the best detector, with a precision score of 74\%, that could be used in search and rescue operations. According to the authors \cite{zafar2021distributed}, CNNs were used for edge classification, while 2D cameras were employed to monitor the flood situation. This paper \cite{cruz2021autonomous} described its methodology to highlight the inadequacy of 2D cameras for search-and-rescue missions, and discussed using Single Shot MultiBox Detector (SSD), YOLO, and Fast R-CNN neural network models to identify victims in post-disaster settings. To construct a flood monitoring and rescue system, the proposed framework \cite{pathan2020iot} integrated IoT and AI technologies. In \cite{sinha2024flood}, the study focused on semantic image segmentation using two deep learning architectures: U-Net, which is a fully convolutional network, and DeepLabv3, to evaluate UAV aerial photos for flood segmentation. In \cite{fawakherji2024multi}, they presented a multi-head encoder-decoder deep learning architecture that efficiently integrated SAR data with UAV optical imagery captured by 2D cameras to enhance flood segmentation and mapping. The Fully Convolutional Network with an 8-pixel prediction stride (FCN-8s) architecture \cite{gebrehiwot2020method}, designed for semantic segmentation, served as the foundation for the deep learning approach used for 2D flood mapping. Before superimposing the findings onto the 3D point cloud produced by Structure from Motion (SfM), the model was refined to classify flooded areas from 2D images, achieving 97\% classification accuracy for inundated regions. To estimate flood levels, the model architecture in \cite{mathew2025flood} analyzed flood photos using Vision Transformers (ViTs) and CNNs. According to the authors \cite{gebrehiwot2019deep}, to properly segment and classify various land-cover types, including water, buildings, vegetation, and roads, from UAV data, this study \cite{gebrehiwot2019deep} used a Fully Convolutional Network with a 16-pixel stride prediction layer (FCN-16s) model to produce a 2D class map. The proposed flood image recognition Mask R-CNN deep learning architecture demonstrated the efficacy of 2D camera images for precisely identifying flood occurrences, achieving a precision of 60.6\%, a recall of 92.2\%, and an F1 score of 73.1 for the flood category \cite{yang2024developing}. In this paper \cite{popescu2018flooded}, they concentrated on Generative Adversarial Networks (GAN), which comprised two primary parts: a discriminator (D) that assessed the authenticity of the generated images by comparing them with reference masks (RM) of the flooded zones and 2D cameras, and a generator (G) that generates synthetic images (SI) from original images (OI) containing flooded zones. According to the authors \cite{hussain2024flood}, images from these 2D cameras were systematically captured by an intelligent, automated system, which then used a Deep CNN to detect flood events and notify a ground station for early warning. The usefulness of both architectures for flood detection was demonstrated by the test results, which showed that GoogleNet achieved the highest accuracy of 92.50\%, and AlexNet followed closely with 92.20\%.

However, compared to 3D sensors, they cannot provide 3D context, e.g., the flood levels relative to submerged artifacts such as houses, vehicles, or humans. 

\begin{table*}[ht]
\centering
\caption{Comparison of related works with the proposed approach for aerial UAV-based flood search and rescue.
\textbf{No.} denotes the reference number of the work as listed in the bibliography.
\textsuperscript{\dag}3D context via monocular depth estimation (no active depth sensor required).}
\label{tab:comparison}
\renewcommand{\arraystretch}{1.35}
\setlength{\tabcolsep}{4pt}
\resizebox{\textwidth}{!}{
\begin{tabular}{cccccccccccc}
\toprule
\multirow{2}{*}{\textbf{No.}}
  & \multirow{2}{*}{\textbf{Year}}
  & \multicolumn{3}{c}{\textbf{Sensor Type}}
  & \multicolumn{3}{c}{\textbf{Detection Capability}}
  & \multicolumn{4}{c}{\textbf{System Properties}} \\
\cmidrule(lr){3-5} \cmidrule(lr){6-8} \cmidrule(lr){9-12}
 & & \textbf{Mono.} & \textbf{LiDAR} & \textbf{Depth/IR}
 & \textbf{Flood Seg.} & \textbf{Victim Det.} & \textbf{Multi-class}
 & \textbf{3D Reconstr.} & \textbf{3D Context} & \textbf{Real-Time} & \textbf{Long Flight} \\
\midrule
\cite{lee2016drone} & 2016
  & \xmark & \cmark & \cmark & \xmark & \cmark & \xmark & \xmark & \cmark & \xmark & \xmark \\
\cite{gebrehiwot2020method} & 2020
  & \cmark & \xmark & \xmark & \cmark & \xmark & \xmark & \xmark & \xmark & \xmark & \cmark \\
\cite{munawar2021application} & 2021
  & \cmark & \xmark & \xmark & \cmark & \xmark & \xmark & \xmark & \xmark & \cmark & \cmark \\  
\cite{illahi2022development} & 2022
  & \xmark & \cmark & \xmark & \xmark & \cmark & \xmark & \xmark & \cmark & \xmark & \xmark \\
\cite{hernandez2022flood} & 2022
  & \cmark & \xmark & \xmark & \cmark & \xmark & \xmark & \xmark & \xmark & \cmark & \cmark \\  
\cite{mulcahy2022aerial} & 2022
  & \cmark & \xmark & \xmark & \xmark & \cmark & \xmark & \xmark & \xmark & \cmark & \cmark \\
\cite{lyu2023unmanned} & 2023
  & \xmark & \xmark & \cmark & \xmark & \cmark & \xmark & \xmark & \cmark & \xmark & \xmark \\
\cite{sinha2024flood} & 2024
  & \cmark & \xmark & \xmark & \cmark & \xmark & \xmark & \xmark & \xmark & \cmark & \cmark \\
\cite{fawakherji2024multi} & 2024
  & \cmark & \xmark & \xmark & \cmark & \xmark & \xmark & \xmark & \xmark & \cmark & \cmark \\
\cite{yang2024developing} & 2024
  & \cmark & \xmark & \xmark & \cmark & \cmark & \xmark & \xmark & \xmark & \cmark & \cmark \\
\cite{hussain2024flood} & 2024
  & \cmark & \xmark & \xmark & \cmark & \xmark & \xmark & \xmark & \xmark & \cmark & \cmark \\
\cite{roman2025uav} & 2025
  & \xmark & \cmark & \xmark & \cmark & \xmark & \xmark & \cmark & \cmark & \xmark & \xmark \\ 
\cite{mathew2025flood} & 2025
  & \cmark & \xmark & \xmark & \cmark & \xmark & \xmark & \xmark & \xmark & \cmark & \cmark \\
\midrule
\textbf{Proposed} & \textbf{2026}
  & \cmark & \xmark & \xmark & \cmark & \cmark & \cmark & \cmark & \cmark\textsuperscript{\dag} & \cmark & \cmark \\
\bottomrule
\multicolumn{12}{l}{\scriptsize
  N.B.: Mono. = Monocular Depth Estimation, Seg. = Segmentation,
  Det. = Detection, Reconstr. = Reconstruction.}
\end{tabular}
}
\end{table*}

\subsection{Research Gaps}
\begin{figure*}
    \centering
    \includegraphics[width=1\linewidth]{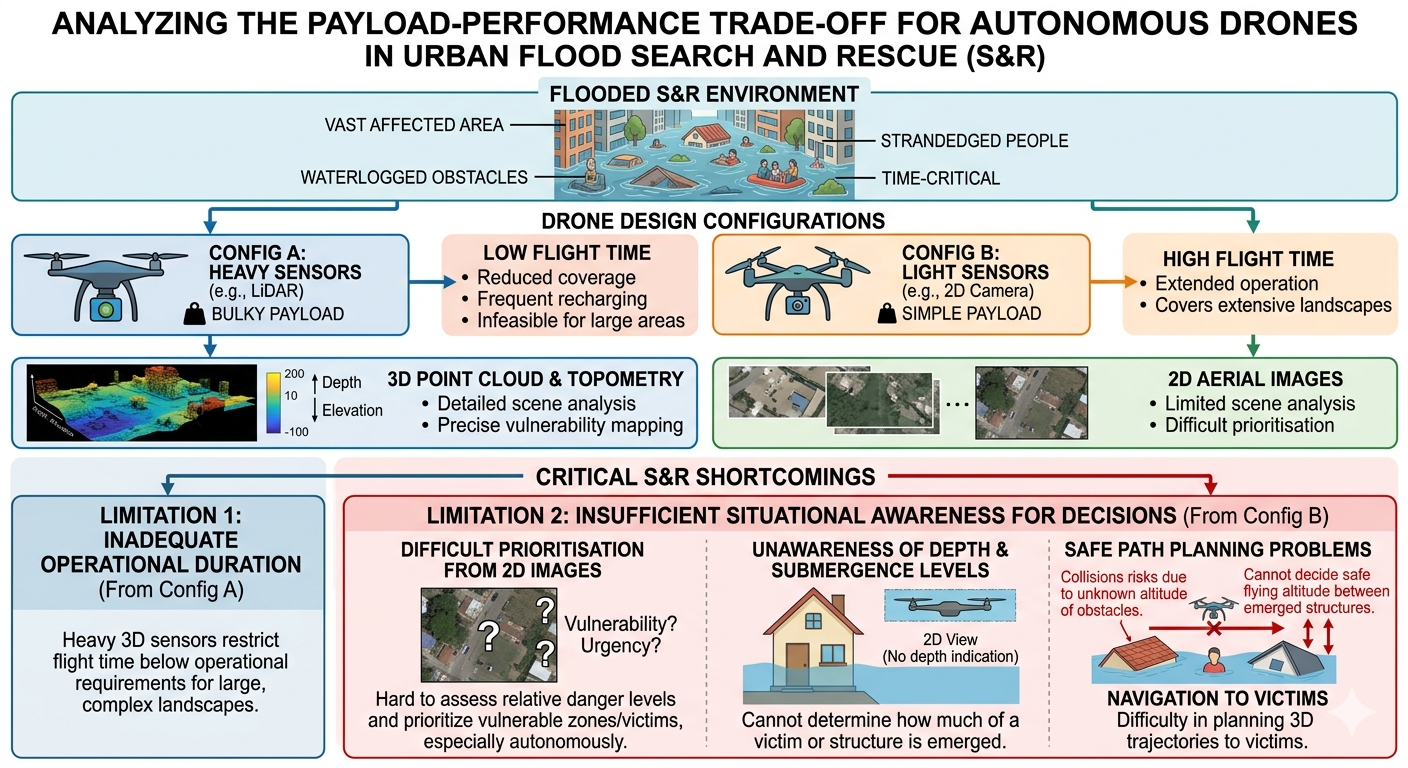}
    \caption{\textbf{Overview illustration} of the payload-performance trade-off in autonomous drone configurations for flood search and rescue operations, highlighting the limitations of heavy sensor drones \textit{(Config A)} in operational duration and light sensor drones \textit{(Config B)} in situational awareness, including challenges in victim prioritization and safe 3D path planning.}
    \label{fig:overview}
\end{figure*}

Existing literature shows that drones equipped with bulky LiDAR sensors for scanning tend to have shorter flight times. On the other hand, drones with simple 2D cameras can operate for longer but cannot scan in 3D. This trade-off is a critical shortcoming for drones deployed for search and rescue. Figure~\ref{fig:overview} illustrates this payload-performance trade-off and highlights the operational limitations of both heavy-sensor (Config~A) and light-sensor (Config~B) are mentioned in Figure~\ref{fig:overview}, drone configurations for autonomous aerial search and rescue missions:

\begin{enumerate}
    \item SAR drones need to operate longer to cover large and complex affected landscapes 
    \item It is difficult to determine from 2D images which infrastructure, such as houses and victims, is more vulnerable and thus requires prioritization when the drone is autonomous.
\end{enumerate}

\subsection{Contribution}
This research intends to compensate for the aforementioned research gap by:

\begin{enumerate}
    \item We propose a monocular depth estimation (MDE \cite{bhoi2019monocular})-based, simultaneously segmented 3D reconstruction pipeline that creates a 3D scene from aerial 2D images and segments objects of interest, such as flooded areas, human victims, structures, and vehicles, in the same scene, providing a 3D context for intelligent and autonomous search-and-rescue decision-making.
    \item We present a benchmarking segmented 3D mapping that operates in real-time with moderate precision and offline with high precision.
    \item A thorough comparison investigating the performance of state-of-the-art segmentation algorithms in flood-affected or waterlogged scenes
    \item We further provide per-scene instance counts and per-instance 3D geometric coordinates for the three distinct, safety-critical categories: human, house, and vehicle. 
   
\end{enumerate}
Table~\ref{tab:comparison} summarizes contemporary studies that address only a subset of these capabilities, either relying on heavier LiDAR or depth sensors for 3D context or restricting 2D camera-based methods to single-class detection without 3D reconstruction. In contrast, the proposed framework simultaneously achieves flood segmentation, multi-class victim and asset detection, and monocular 3D reconstruction while retaining real-time, long-duration flight capability, closing the gap left by existing approaches. 

The rest of the paper is organized as follows: Section \ref{sec:method} describes the methodology and system architecture used in this paper. Section \ref{sec:result} presents the results, whereas Section \ref{sec:discuss} discusses the results and the limitations of the proposed approach. Finally, Section \ref{sec:conclusion} and \ref{sec:FW} conclude this paper and discuss the directions for future work.

\section{Methodology}
\label{sec:method}
In this section, the proposed method is described in three parts: the datasets we used for training and evaluation, as mentioned in Section~\ref{sec:datasets}; the training configuration in Section~\ref{sec:train}; and, in Section~\ref{sec:archi}, our end-to-end system architecture is presented. The complete inference procedure is then summarized as a single algorithm at the end in Section~\ref{sec:algo}.


\subsection{Datasets}
\label{sec:datasets}

\label{sec:datasets2}

We evaluate our proposed framework on a unified flood-disaster dataset, which is assembled by merging six domain-specific sources from the Roboflow platform, since no single publicly available dataset covers all four target classes, such as \textit{flood} (inundated terrain), \textit{human} (affected persons), \textit{vehicle} (submerged or partially submerged vehicles), and \textit{house} (submerged or partially submerged structures) simultaneously. There are three single-class sources to fill the gap in labeled people and vehicles in flood imagery: \textit{vehicle-segmentation dataset}~\cite{vehicle-segmentation-7picx_dataset} (vehicles), \textit{person dataset}~\cite{person-ayyjk_dataset} (people), and \textit{Human segmentation from Crowd Dataset}~\cite{human-segmentation-from-crowd_dataset} (people). The remaining three sources are \textit{flood detection dataset}~\cite{flood-detection-zcluw_dataset}, \textit{flood dataset}~\cite{flood-4qmlk_dataset}, and \textit{Flood Dataset}~\cite{flood-4oe1x_dataset}, which provide multi-class coverage across all four classes. To support instance-level polygon-mask annotation, all sources were exported in COCO-segmentation format; the train/validation/test split for each source is listed in Table~\ref{tab:datasets}. The merged dataset consists of 5,021 images, divided into 3,866 training, 434 validation, and 721 test images. Before training, all images were standardized to a uniform resolution of $432 \times 432$ pixels, and the polygon-mask coordinates were rescaled accordingly.

\begin{table*}[ht]
\centering
\caption{Summary of the six constituent datasets merged into the unified training corpus.
Train/Val/Test splits and total image counts are shown per source.}
\label{tab:datasets}
\renewcommand{\arraystretch}{1.3}
\setlength{\tabcolsep}{6pt}
\begin{tabular}{llcccc}
\toprule
\textbf{Datasets} & \textbf{Classes} & \textbf{Train} & \textbf{Val} & \textbf{Test} & \textbf{Total} \\
\midrule
vehicle-segmentation Dataset\cite{vehicle-segmentation-7picx_dataset}  & Vehicle                          & 645   & 79  & 63  & 787   \\
person dataset\cite{person-ayyjk_dataset} & Human                            & 147   & 78  & 82  & 307   \\
Human segmentation from Crowd Dataset\cite{human-segmentation-from-crowd_dataset} & Human                            & 338   & 49  & 96  & 483   \\
flood detection dataset\cite{flood-detection-zcluw_dataset}        & Flood, Human, Vehicle, House     & 946   & 112 & 115 & 1,173 \\
flood dataset\cite{flood-4qmlk_dataset}        & Flood, Human, Vehicle, House     & 196   & 29  & 56  & 281   \\
Flood Dataset\cite{flood-4oe1x_dataset}        & Flood, Human, Vehicle, House     & 1,594 & 87  & 309 & 1,990 \\
\midrule
\textbf{Combined} & \textbf{All four classes}       & \textbf{3,866} & \textbf{434} & \textbf{721} & \textbf{5,021} \\
\bottomrule
\end{tabular}
\end{table*}

\subsection{Training Configuration}
\label{sec:train}
We used five segmentation models, YOLOv8l-seg~\cite{sapkota2025ultralytics}, YOLOv9e-seg~\cite{wang2024yolov9}, YOLO11l-seg~\cite{khanam2024yolov11}, YOLO26l-seg~\cite{sapkota2025yolo26}, and RF-DETR-Seg-Medium~\cite{rf-detr}, which were fine-tuned on the merged dataset of 5,021 images at an input resolution of $432 \times 432$ pixels for 100 epochs under identical training conditions, ensuring a fair and reproducible comparison. Depth Anything 3 (DA3)~\cite{lin2025depth} is used off-the-shelf without fine-tuning; this choice is justified in Section~\ref{sec:da3}.

\subsection{System Architecture}
\label{sec:archi}
\begin{figure*}[t]
    \centering
    \includegraphics[width=1\linewidth]{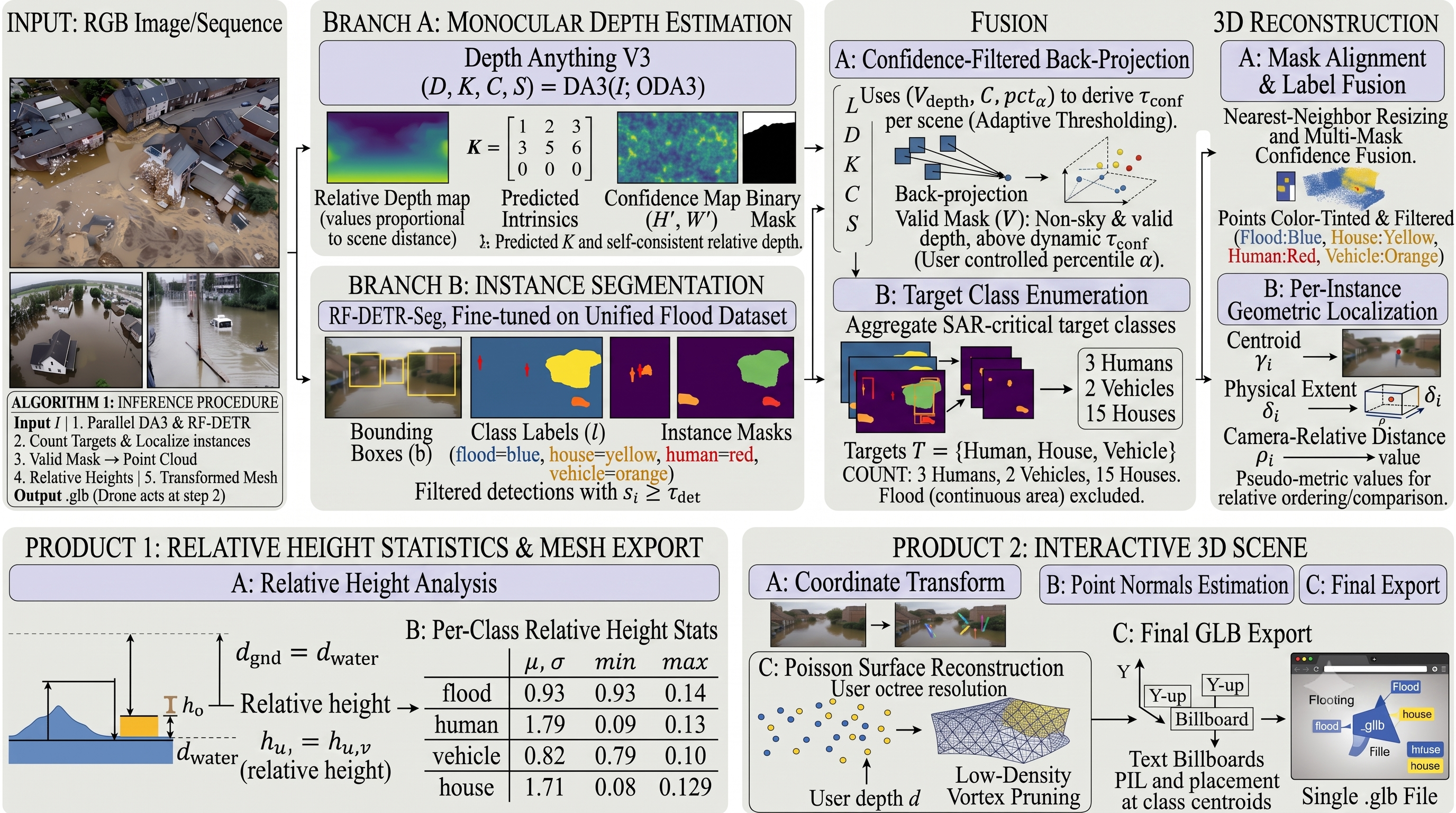}
    \caption{\textbf{Pipeline Overview:} End-to-end flood-level detection pipeline, showing the complete processing workflow from multiple images as input to the final 3D flood model and height statistics.}
    \label{fig:pipeline}
\end{figure*}

Our end-to-end flood level detection pipeline is depicted in Figure~\ref{fig:pipeline}. For monocular depth estimation\cite{bhoi2019monocular}, a single RGB image from a real-time drone feed or offline data passes through Depth Anything 3 (DA3)\cite{lin2025depth} for depth estimation and camera intrinsic prediction; for instance segmentation (e.g., house, human, flood, and vehicles), we implement RF-DETR-Seg-Medium\cite{rf-detr} and four YOLO models. A semantically labeled 3D point cloud is generated by fusing the depth map and segmentation masks through confidence-filtered back-projection. This is converted into a triangular mesh output as a \texttt{.glb} file for interactive online viewing, along with per-class relative height information, via a Poisson surface reconstruction\cite{kazhdan2006poisson} stage.

\subsubsection{Depth Estimation}
\label{sec:da3}

A single input RGB image from our merged dataset, $\mathbf{I} \in \mathbb{R}^{H \times W \times 3}$ that is demonstrated in Figure~\ref{fig:pipeline} mentioned in Branch A: Monocular Depth Estimation, is processed at an internal resolution of $(H', W')$, where DA3 produces four outputs:
\begin{align}
  (\mathbf{D},\; \mathbf{K},\; \mathbf{C},\; \mathbf{S}) = f_{\mathrm{DA3}}(\mathbf{I};\,\theta_{\mathrm{DA3}})
  \label{eq:sample_image}
\end{align}

where $\mathbf{D} \in \mathbb{R}^{H' \times W'}$ is the \emph{relative} depth map, whose values are proportional to scene distance but not measured in absolute metric units. $\mathbf{K} \in \mathbb{R}^{3\times 3}$ is the predicted pinhole intrinsic matrix, $\mathbf{C} \in [0,1]^{H' \times W'}$ is a per-pixel random confidence map, and $\mathbf{S} \in \{0,1\}^{H' \times W'}$ is a binary sky mask. The main advantages of DA3\cite{lin2025depth} are that $\mathbf{K}$ can be predicted directly from the image instead of being obtained through calibration, and that depth values are internally consistent within an image, enabling robust geometric comparisons between different regions. We chose DA3 because it outperforms other state-of-the-art architectures in monocular depth estimation, as described in Table~\ref{tab:da3_depth} and reproduced from\cite{lin2025depth}. Therefore, no fine-tuning was applied to DA3; the metrics presented in\cite{lin2025depth} are consistent with the expected performance of DA3 in the various scenes shown in the dataset.

\begin{table}[ht]
\centering
\caption{Monocular Depth Comparisons ($\delta_1 \uparrow$). Reproduced from \cite{lin2025depth}.}
\label{tab:da3_depth}
\begin{tabular}{lccccccc}
\hline
\textbf{Method} & \textbf{KITTI} & \textbf{NYU} & \textbf{SINTEL} & \textbf{ETH3D} & \textbf{DIODE} & \textbf{Rank} \\
\hline
DA2     & 94.6 & 97.9 & 77.2 & 86.5 & 95.2 & 2.60 \\
VGGT    & 91.7 & 97.9 & 67.9 & 97.5 & 95.3 & 3.75 \\
DA3     & \textbf{95.3} & 97.4 & 75.5 & \textbf{98.6} & 95.4 & \textbf{2.20} \\
Teacher & 97.2 & \textbf{97.9} & \textbf{81.4} & \textbf{99.8} & \textbf{96.6} & \textbf{1.00} \\
\hline
\end{tabular}
\end{table}

\subsubsection{Instance Segmentation}
\label{sec:seg}
From the pipeline overview as depicted in Figure~\ref{fig:pipeline} we can see a second branch, which is instance segmentation, that parallelly work with the monocular depth estimation section, where a detection-segmentation vision-based transformer model, RF-DETR-Seg-Medium\cite{rf-detr}, and YOLO segmentation variants are used and fine-tuned on our dataset that contains the classes of interest (e.g.\ \textit{flood}, \textit{human}, \textit{vehicle}, and \textit{house}). Given $\mathbf{I}$, the model generates:
\begin{align}
  \mathcal{D} = \{(b_i,\; \ell_i,\; s_i,\; \mathbf{M}_i)\}_{i=1}^{N}
  \label{equ:instance_seg}
\end{align}
where $b_i$ is the predicted bounding box, $\ell_i \in \mathbb{Z}_{\geq 0}$ the class label, $s_i \in [0,1]$ the detection confidence score, and $\mathbf{M}_i \in \{0,1\}^{H \times W}$ the binary instance mask. The predictions are satisfied, when $s_i \geq \tau_{\mathrm{det}}$ are maintained. In Equation~\eqref{equ:instance_seg}, these detections establish a defined set $\mathcal{D}$, and where $\tau_{\mathrm{det}}$ is a user-configurable threshold.

\subsubsection{Target-Class Counting}
\label{sec:count}
Not all four segmented classes correspond to countable, safety-critical entities: \textit{flood} denotes a contiguous inundated region rather than discrete objects, whereas \textit{human}, \textit{house}, and \textit{vehicle} are the entities an autonomous rescue system must count and prioritize. We therefore define the SAR-critical target set $\mathcal{T} = \{\mathrm{human},\, \mathrm{house},\, \mathrm{vehicle}\}$ in Equation (\ref{equ:count_assign}) and Equation (\ref{equ:count}) due to our segmentation models are fine-tuned across six heterogeneous datasets whose label vocabularies differ (a victim may be annotated as ``person'', ``people'', or ``pedestrian''), each target $t \in \mathcal{T}$ is associated with a synonym keyword set $\mathcal{K}_t$. A detection $i$ with class name $\mathrm{name}(\ell_i)$ is assigned to the first target whose keyword set matches a substring of that name:
\begin{align}
  \mathrm{assign}(i) = \operatorname*{arg\,first}_{t \in \mathcal{T}}\;
  \mathbb{1}\!\left[\exists\, k \in \mathcal{K}_t : k \subseteq \mathrm{name}(\ell_i)\right]
  \label{equ:count_assign}
\end{align}
and the per-class instance count is
\begin{align}
  n_t = \left|\{\, i : \mathrm{assign}(i) = t \,\}\right|, \qquad t \in \mathcal{T}.
  \label{equ:count}
\end{align}

Each detection is assigned to at most one target class. Counting operates directly on the confidence-filtered detection set (detections with $s_i \geq \tau_{\mathrm{det}}$) and is independent of depth, so the victim and asset-load estimate $\{n_{\mathrm{human}}, n_{\mathrm{house}}, n_{\mathrm{vehicle}}\}$ is available even before 3D reconstruction and can be streamed to the ground station as an early situational summary.

\subsubsection{Confidence-Filtered Back-Projection}
\label{sec:backproj}

A valid pixel mask $\mathbf{V} \in \{0,1\}^{H' \times W'}$ and the confidence threshold respectively is computed as:
\begin{align}
  V_{u,v} = \mathbb{1}[D_{u,v} > 0]
           \cdot \mathbb{1}[S_{u,v} = 0]
           \cdot \mathbb{1}[C_{u,v} \geq \tau_{\mathrm{conf}}]
           \label{equ:pixel_mask}
\end{align}
\begin{align}
  \tau_{\mathrm{conf}} = \min\!\left(
    \mathrm{pct}_{\alpha}(\mathbf{C}[\mathbf{V}_{\mathrm{depth}}]),\;
    \mathrm{pct}_{90}(\mathbf{C}[\mathbf{V}_{\mathrm{depth}}])
  \right)
  \label{equ:confidence_threshold}
\end{align}
where $\mathrm{pct}_{\alpha}$ is the $\alpha$-th percentile calculated over non-sky, valid-depth pixels. $\alpha$ (default 10), permitting tunable rejection of low-confidence and sky regions, uses random values that are drawn in the Fusion section of Figure~\ref{fig:pipeline}. Each valid pixel $(u,v)$ is back-projected to 3D camera coordinates following DA3's formulation. A unit ray is formed by applying the inverse intrinsic matrix, then scaled by the depth value:
\begin{align}
  \mathbf{r}_{u,v} &= \mathbf{K}^{-1} \begin{bmatrix} u \\ v \\ 1 \end{bmatrix} \\[4pt]
  \mathbf{p}_{u,v} &= \mathbf{r}_{u,v} \cdot D_{u,v}
\end{align}
This generates a dense point cloud $\mathcal{P} = \{(\mathbf{p}_{u,v},\, \mathbf{c}_{u,v})\}$ where $\mathbf{c}_{u,v}$ denotes the RGB colour from the image processed by DA3's, which predicts $\mathbf{K}$ directly from the image without requiring external sources. 

\subsubsection{Mask Alignment and Label Transfer}
\label{sec:label}

The RF-DETR-Seg-Medium and YOLO output masks at the original image resolution of $(H, W)$, while back-projection operates at DA3's resolution $(H', W')$. We resize masks using nearest-neighbour interpolation to preserve hard boundaries from Equation~\eqref{equ:mask_resize}. The label of the highest-confidence overlapping detection builds a label map $\mathbf{L} \in \mathbb{Z}^{H' \times W'}$ for each assigned pixel. Our system processes detections in order of increasing confidence, permitting higher-confidence masks that replace lower-confidence masks. We assign the background label $\ell = -1$ to pixels not covered by any detection. Each 3D point $\mathbf{p}_{u,v}$ assumes the corresponding label $L_{u,v}$, and colour-tints the points belonging to detected classes for visualization, as designed in Figure~\ref{fig:pipeline}.

\begin{align}
  \tilde{\mathbf{M}}_i = \mathrm{resize}_{\mathrm{NN}}(\mathbf{M}_i,\; H',\; W')
  \label{equ:mask_resize}
\end{align}
\begin{align}
  \hat{\mathbf{c}} = 0.6\,\mathbf{c}_{\mathrm{orig}} + 0.4\,\mathbf{c}_{\mathrm{class}}
  \label{eq:class}
\end{align}
where $\mathbf{c}_{\mathrm{class}}$ is a predefined per-class colour in Equation (\ref{eq:class}) (blue for \textit{flood}, yellow for \textit{house}, red for \textit{human}. and orange for \textit{vehicle}).

\subsubsection{Per-Instance 3D Geometric Localization}
\label{sec:loc3d}
Counting establishes how many target entities are present; localization builds where each one lies in the scene. To distinguish two detections of the same class, we construct an instance-index map $\mathbf{L}_{\mathrm{inst}} \in \mathbb{Z}^{H' \times W'}$ alongside the class-label map $\mathbf{L}$, assigning each valid pixel the index of its source detection under the same ascending-confidence overwrite rule (background pixels receive $-1$). For every detection $i$, let be its back-projected point subset-
\begin{align}
  \mathcal{P}_i = \left\{\, \mathbf{p}_{u,v} \in \mathcal{P} : (L_{\mathrm{inst}})_{u,v} = i \,\right\}
  \label{equ:instance_points}
\end{align}
when $\mathcal{P}_i \neq \varnothing$, we compute its centroid, physical extent, and camera-relative distance in the camera frame ($X$~=~right, $Y$~=~down, $Z$~=~forward depth), whose origin is the camera centre:
\begin{align}
  \boldsymbol{\gamma}_i &= \frac{1}{|\mathcal{P}_i|} \sum_{\mathbf{p} \in \mathcal{P}_i} \mathbf{p}
  \label{eq: centroid}\\[2pt]
  \boldsymbol{\delta}_i &= \max_{\mathbf{p} \in \mathcal{P}_i} \mathbf{p} \;-\; \min_{\mathbf{p} \in \mathcal{P}_i} \mathbf{p}
  \label{eq: extent}\\[2pt]
  \rho_i &= \lVert \boldsymbol{\gamma}_i \rVert_2
  \label{eq: distance}
\end{align}
where the $\max/\min$ are taken element-wise, so $\boldsymbol{\delta}_i$ is the axis-aligned 3D bounding-box extent (width\,$\times$\,height\,$\times$\,depth) and $\rho_i$ is the Euclidean distance of the instance centroid from the camera. Detections whose pixels fall entirely within sky or low-confidence regions yield $\mathcal{P}_i = \varnothing$ in Equation (\ref{equ:instance_points}), and are retained with null geometry, so that the reported count and the localizable subset remain mutually consistent. Per target class, we additionally aggregate the instance count, mean centroid, and mean/min/max distance. Because the depth map $\mathbf{D}$ is \textit{relative, not metric}, $\boldsymbol{\gamma}_i$, $\boldsymbol{\delta}_i$, and $\rho_i$ share accordingly in Equations (\ref{eq: centroid}), (\ref{eq: extent}), and (\ref{eq: distance}), the same arbitrary scale as $\mathbf{D}$; they are therefore used comparatively, e.g., ranking victims by proximity $\rho_i$ or ordering rooftops by exposure, rather than as absolute measurements. This per-instance geometry, reported for the three SAR-critical target classes, forms the spatial layer on which autonomous triage prioritization operates.

\subsubsection{Relative Height Statistics}
\label{sec:height}

Depth values are self-consistent within a single image because of DA3; differences between depths provide \emph{relative} height in Equation (\ref{eq:height}) offsets between various scene regions. The 95th percentile of all valid depth values is referred to as a ground reference, where a robust estimation of the farthest visible surface, such as ground or water, and the relative height in Equation~\eqref{equ:height} of each valid point is:
\begin{align}
  d_{\mathrm{gnd}} = \mathrm{pct}_{95}\!\left(\{D_{u,v} : V_{u,v} = 1\}\right)
  \label{eq:height}
\end{align}
\begin{align}
  h_{u,v} = d_{\mathrm{gnd}} - D_{u,v}
  \label{equ:height}
\end{align}

when $h\approx 0$, points are at ground or water-surface level; points that extend toward the camera, for instance, rooftops or elevated floodwater, have $h > 0$, as defined in Figure~\ref{fig:pipeline}. These are \textit{relative, not metric} values; they indicate the proximity of a point to the camera relative to the reference surface, using the same arbitrary units as $\mathbf{D}$. We measure per-class statistics $\{\mu_\ell,\, \tilde{h}_\ell,\, h^{\min}_\ell,\, h^{\max}_\ell,\, \sigma_\ell\}$ for each label $\ell$. From these pairwise differentials $\Delta h_{\ell_1,\ell_2} = |\mu_{\ell_1} - \mu_{\ell_2}|$, we can indicate the level of the flood water surface that appears relative to the base of a nearby structure within the same image.
\subsubsection{Surface Reconstruction and GLB Export}
\label{sec:mesh}

After evaluating the relative height from the image, a triangle mesh is created from the labeled point cloud $\mathcal{P}$ by using Poisson surface reconstruction\cite{kazhdan2006poisson} in Equation (\ref{eq:inverse}). The coordinate system is first transformed from camera convention (Y-down, Z-forward) to the glTF/GLB viewer convention (Y-up, Z-toward-viewer) by negating both Y and Z:
\begin{align}
  \tilde{\mathbf{p}} = \begin{bmatrix} x \\ -y \\ -z \end{bmatrix}
  \label{eq:inverse}
\end{align}

We determine and orient point normals toward the camera origin before reconstruction, and ensure that the viewer-facing surface is correctly lit. The octree resolution: lower values yield faster, coarser meshes; higher values produce finer geometric detail, all of which are controlled by the Poisson depth parameter $d \in \{6,\ldots,12\}$. To remove boundary artifacts, vertices below the 5th percentile of reconstruction density are eliminated. The Open3D mesh is converted into \texttt{trimesh} and enhanced with per-class floating text billboards: double-sided textured quads rendered using PIL (class name, coloured background) and positioned $1.2\,w_{\mathrm{bb}}$ above each class centroid along the Y-axis, where $w_{\mathrm{bb}} = 0.12 \times \max(\text{scene extent})$. Finally, we export the complete scene as a single \texttt{.glb} file for in-browser rendering using Gradio's \texttt{Model3D} App, it demonstrated in Interactive 3D Scene section of Figure~\ref{fig:pipeline}.

\subsubsection{Algorithm Summary}
\label{sec:algo}

\begin{algorithm}[ht]
\caption{Flood Level Detection Pipeline}
\label{alg:pipeline}
\begin{algorithmic}[1]
\Require Image $\mathbf{I}$, seg weights, thresholds $\tau_{\mathrm{det}},\alpha$, Poisson depth $d$
\Ensure GLB mesh, relative height statistics, target counts $\{n_t\}$, per-instance 3D locations
\State $\mathbf{D},\mathbf{K},\mathbf{C},\mathbf{S} \gets f_{\mathrm{DA3}}(\mathbf{I})$
\State $\mathcal{D} \gets f_{\mathrm{Seg}}(\mathbf{I};\,\tau_{\mathrm{det}})$
\State $\{n_t\} \gets \textsc{CountTargets}(\mathcal{D})$ \Comment{human / house / vehicle}
\State Build valid mask $\mathbf{V}$ from $\mathbf{D},\mathbf{C},\mathbf{S},\alpha$
\State $\mathcal{P} \gets \{(\mathbf{K}^{-1}\mathbf{u}\cdot D_{u,v},\;\mathbf{c}_{u,v}) : V_{u,v}=1\}$
\State Resize masks $\tilde{\mathbf{M}}_i$; build label map $\mathbf{L}$ and instance map $\mathbf{L}_{\mathrm{inst}}$
\State Assign labels and class colours to $\mathcal{P}$
\State \textbf{for} each instance $i$: $\boldsymbol{\gamma}_i \gets \mathrm{mean}(\mathcal{P}_i)$, $\boldsymbol{\delta}_i \gets \max{-}\min(\mathcal{P}_i)$, $\rho_i \gets \lVert\boldsymbol{\gamma}_i\rVert_2$ \Comment{3D locations}
\State Compute $d_{\mathrm{gnd}}$; derive per-class relative heights
\State Flip axes; orient normals toward camera origin
\State Poisson reconstruction at depth $d$; prune low-density vertices
\State Attach floating text billboards at class centroids
\State Export scene as \texttt{.glb}
\end{algorithmic}
\end{algorithm}

Algorithm~\ref {alg:pipeline} summarises the inference procedure. The pipeline accepts a single RGB image $\mathbf{I}$ from the datasets along with three scalar hyper-parameters, such as detection threshold $\tau_{\mathrm{det}}$, confidence percentile $\alpha$, and Poisson depth $d$, and generates a semantically labeled \texttt{.glb} mesh together with per-class relative height statistics, the target counts $\{n_t\}$, and per-instance 3D locations. Processing begins with two parallel inference calls (lines 1--2): DA3 determines the relative depth map $\mathbf{D}$, predicted intrinsic matrix $\mathbf{K}$, per-pixel confidence $\mathbf{C}$, and binary sky mask $\mathbf{S}$, whereas RF-DETR-Seg-Medium returns all instance detections whose confidence exceeds $\tau_{\mathrm{det}}$. From these detections, the three SAR-critical target classes are enumerated (line 3, Eq.~\eqref{equ:count}), producing a victim- and asset-load estimate that does not depend on depth. An adaptive confidence threshold $\tau_{\mathrm{conf}}$, derived from the $\alpha$-th and 90th percentiles of $\mathbf{C}$, defines the valid pixel mask $\mathbf{V}$ together with positivity and sky conditions (line 4). Each valid pixel is back-projected through $\mathbf{K}^{-1}$ and scaled by its depth value to yield a dense, coloured 3D point cloud $\mathcal{P}$ (line 5). Segmentation masks are resampled to DA3's internal resolution via nearest-neighbour interpolation, from which a class-label map $\mathbf{L}$ and an instance-index map $\mathbf{L}_{\mathrm{inst}}$ are built by iterating detections in ascending confidence order so that higher-confidence masks overwrite lower-confidence ones in overlapping regions (line 6). Each point in $\mathcal{P}$ inherits its label colour through a weighted blend of its source RGB value and a predefined class colour (line 7). For every detected instance, the points sharing its index in $\mathbf{L}_{\mathrm{inst}}$ are aggregated into a 3D centroid $\boldsymbol{\gamma}_i$, an axis-aligned bounding-box extent $\boldsymbol{\delta}_i$, and a camera-relative distance $\rho_i$ (in line 8; Equations.~\eqref{eq: centroid}--\eqref{eq: distance}); this per-instance geometry is retained for the three target classes to drive downstream prioritization. A robust ground-reference depth $d_{\mathrm{gnd}}$ is estimated as the 95th percentile of all valid depth values, from which per-point relative heights $h_{u,v}$ are computed and aggregated into per-class descriptive statistics $\{\mu_\ell, \tilde{h}_\ell, h^{\min}_\ell, h^{\max}_\ell, \sigma_\ell\}$ (line 9). Then, point coordinates are flipped to the glTF axis convention and surface normals are oriented toward the camera origin (line 10); Poisson surface reconstruction\cite{kazhdan2006poisson} at depth $d$ converts $\mathcal{P}$ into a triangle mesh $\mathcal{M}$, with low-density boundary vertices pruned at the 5th percentile of reconstruction density (line 11). Finally, floating text billboards are stabilized above each class centroid, and the complete scene is exported as a single \texttt{.glb} file for interactive in-browser visualization (lines 12--13). For real-time applications, the drone in question can act as soon as the target counts and per-instance locations (lines 3 and 8) are available. \textit{For more detailed path planning in post-processing, the final mesh output might be required for simulation purposes.}

\section{Results}
\label{sec:result}

In this section, we evaluate our proposed framework across two categories: \textit{(A) Segmentation Performance}, comparing five deep learning architectures on pixel-level delineation of four classes, such as \textit{human} (affected persons), \textit{vehicle} (submerged or partially submerged vehicles), \textit{house} (submerged or partially submerged houses), and \textit{flood} (inundated terrain regions); and \textit{(B) 3D Reconstruction Performance}, assessing the geometric fidelity and semantic coherence of the resulting point cloud. Furthermore, in Section~\ref{sec:outputs}, we characterize our pipeline's structured outputs for per-scene target counts and per-instance 3D localization.  

\subsection{Segmentation Performance}
\label{sec:seg2}
All five models are compared under identical settings: each was fine-tuned for 100 epochs on the merged 5,027-image corpus at an input resolution of $432 \times 432$ and evaluated on the held-out 721-image test split, so that the differences reported below are attributable to architecture rather than to data or training schedule. Accuracy is reported as COCO-style \textit{mask} mAP, both at a fixed IoU of 0.50 (mAP@50) and averaged over IoU $= 0.50$--$0.95$ in steps of 0.05 (mAP@50-95); precision, recall, and F1 are computed on the same masks at the default detection threshold $\tau_{\mathrm{det}}$. Efficiency is measured as single-image latency at batch size~1 on a GPU, from which FPS $= 1000\,/\,\text{latency}$, while parameter counts and checkpoint sizes refer to the fine-tuned weights. Table~\ref{tab:full} summarizes overall and per-class instance segmentation metrics together with model complexity and inference speed, providing a single reference for all comparisons that follow.

\begin{table*}[ht]
  \centering
  \caption{Segmentation performance and efficiency summary.
           mAP values in \%; H/V/Ho/F = per-class mask mAP@50-95 for
           Human/Vehicle/House/Flood.
           Bold indicates the best value per column.}
  \label{tab:full}
  \renewcommand{\arraystretch}{1.3}
  \resizebox{\textwidth}{!}{%
  \begin{tabular}{l c c c c c c c c c c c c c}
    \toprule
    \textbf{Model} &
    \textbf{mAP@50} & \textbf{mAP@50-95} &
    \textbf{Prec.} & \textbf{Recall} & \textbf{F1} &
    \textbf{H} & \textbf{V} & \textbf{Ho} & \textbf{F} &
    \textbf{Params (M)} & \textbf{Size (MB)} & \textbf{Latency (ms)} & \textbf{FPS} \\
    \midrule
    YOLOv8l-seg~\cite{sapkota2025ultralytics}
      & 86.7 & 53.9 & \textbf{95.8} & 88.7          & 92.1
      & 25.3 & 57.2 & 58.1          & \textbf{79.3}
      & 45.9 & 92.3  & 35.2  & 28 \\
    YOLOv9e-seg~\cite{wang2024yolov9}
      & 86.1 & 52.6 & 93.2          & \textbf{90.0} & 91.5
      & 23.9 & 56.0 & 57.0          & 78.0
      & 59.7 & 121.9 & 32.6  & 31 \\
    YOLO26l-seg~\cite{sapkota2025yolo26}
      & 84.1 & 52.1 & 93.4          & 87.9          & 90.6
      & 21.5 & 56.0 & 57.1          & 78.8
      & 27.9 & 63.4  & 34.7  & 29 \\
    YOLO11l-seg~\cite{khanam2024yolov11}
      & 84.6 & 52.1 & 87.3          & 80.6          & 83.8
      & 21.1 & 56.4 & 57.3          & 79.0
      & \textbf{27.6} & \textbf{55.9} & \textbf{6.4} & \textbf{156} \\
    \midrule
    \textbf{RF-DETR-Medium}~\cite{rf-detr}
      & \textbf{94.6} & \textbf{67.2} & 96.4 & 92.1 & \textbf{94.2}
      & \textbf{51.3} & \textbf{73.5} & \textbf{73.8} & 78.6
      & 35.7 & 429.2\textsuperscript{\dag} & 121.4 & 8 \\
    \bottomrule
    \multicolumn{14}{l}{\scriptsize
      A deployable ONNX export would be substantially smaller.
      FPS $= 1000\,/\,\text{latency (ms)}$, measured at batch size~$= 1$
      on a GPU.}
  \end{tabular}%
  }
\end{table*}

\subsubsection{Mask Quality}
\label{sec:overall}
RF-DETR-Seg-Medium\cite{rf-detr} achieves a mask mAP@50-95 of 67.2\%, outperforming the YOLO cluster that accounts for 52.1--53.9\% by 13.3--15.1 percentage points and leading on mAP@50 (94.6\%) by 7.9--10.5 pp (percentage points). It also records the highest F1-score, which is 94.2\%, and the best precision among all five models. The four YOLO models are closely aligned, extending across only 1.8 pp in mAP@50-95, which indicates that architectural differences within the YOLO family have limited influence on this combined dataset. YOLO11l-seg\cite{khanam2024yolov11} is the weakest within the cluster in terms of precision 87.3\% and recall which is at 80.6\%, while producing the lowest F1-score that holds 83.8\%, and suggests its detection threshold requires further calibration for this domain.
\begin{figure}[t]
  \centering
  \includegraphics[width=\linewidth]{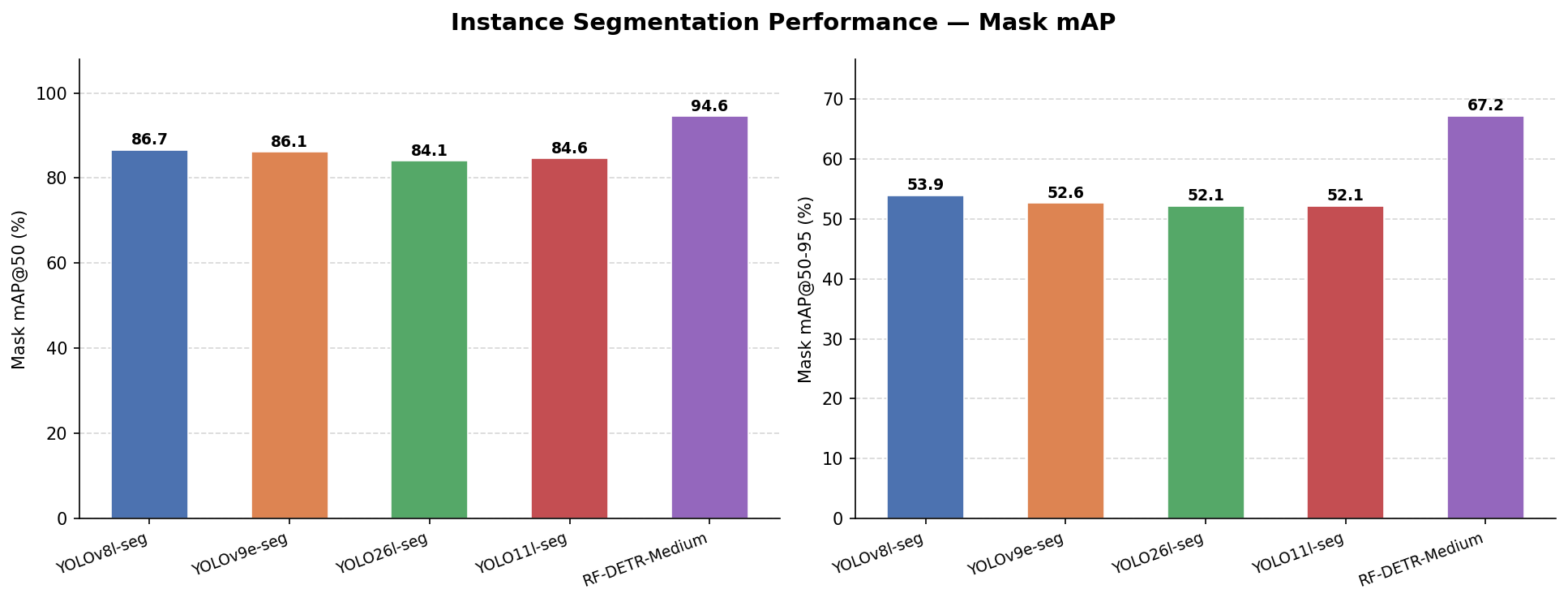}
  \caption{Overall mask mAP@50 (left) and mAP@50-95 (right). RF-DETR-Medium leads decisively on both; the four YOLO variants cluster within 2.6~pp of each other on mAP@50 and within 1.8~pp on mAP@50-95.}
  \label{fig:bar_overall}
\end{figure}

Figure~\ref{fig:bar_overall} makes this separation visually explicit across the two overall mask metrics. In the left panel (mAP@50), the four YOLO variants form a tight band spanning 84.1--86.7\%, whereas RF-DETR-Seg-Medium rises to 94.6\%, clearing the best YOLO model (YOLOv8l-seg) by 7.9~pp. The right panel (mAP@50-95) preserves the same ordering but widens the gap markedly: the YOLO band compresses to 52.1--53.9\% while RF-DETR-Seg-Medium reaches 67.2\%, a lead of 13.3~pp over YOLOv8l-seg. That the margin nearly doubles when moving from the loose IoU~$=0.50$ criterion to the averaged 0.50--0.95 criterion indicates that the transformer's advantage lies less in \textit{finding} objects than in delineating their boundaries precisely: all five models localize the coarse object footprint comparably, but only RF-DETR-Seg-Medium sustains mask agreement as the IoU requirement tightens. The near-flatness of the YOLO bars in both panels reinforces the observation that architectural revisions within the YOLO family transfer little benefit to this domain.
\begin{figure}[t]
  \centering
  \includegraphics[width=\linewidth]{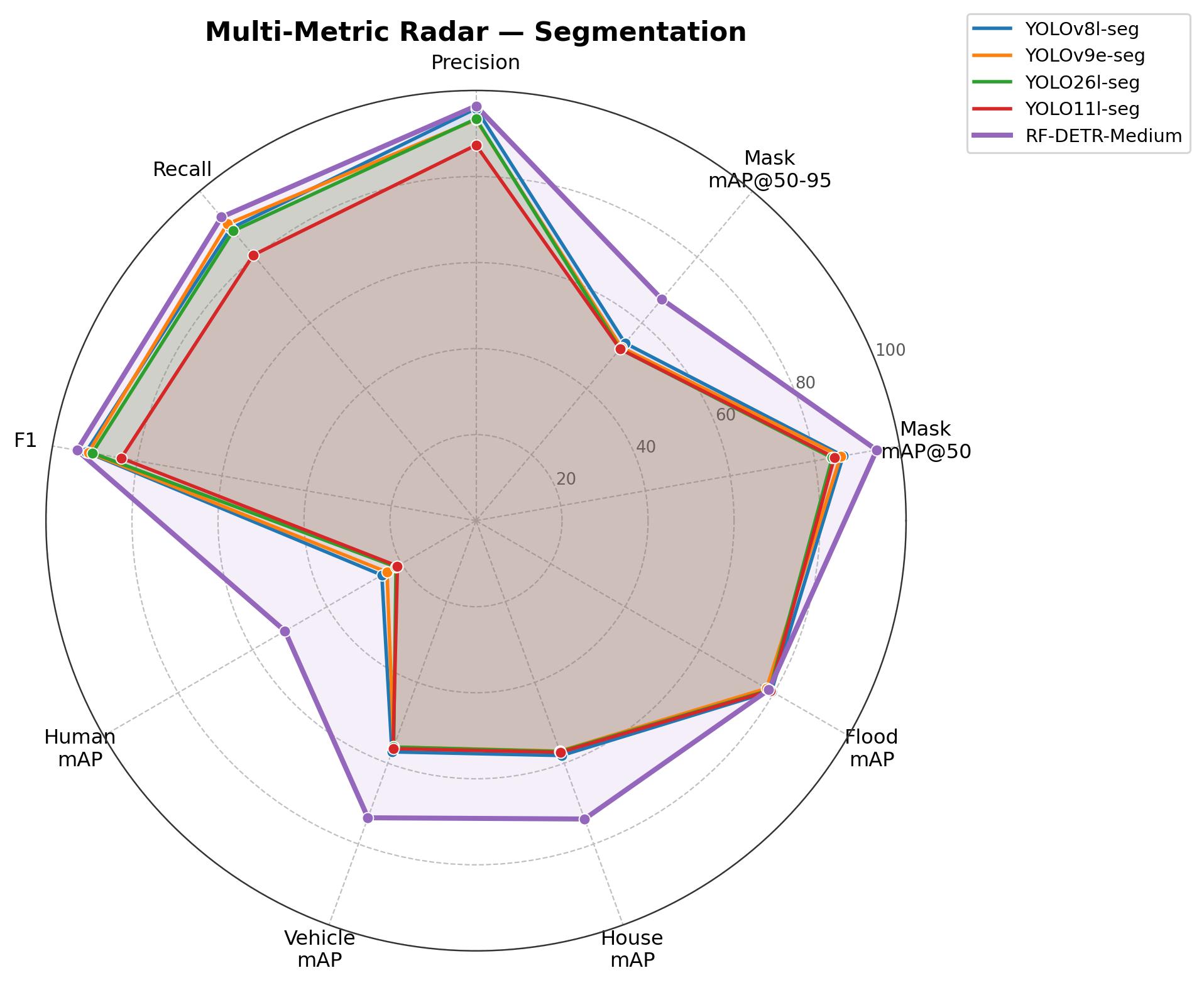}
  \caption{Multi-metric radar chart over nine accuracy axes (precision,
           recall, F1, mask mAP@50, mask mAP@50-95, and the four per-class
           mask mAP@50-95 scores). RF-DETR-Seg-Medium (purple) encloses the YOLO
           cluster on every axis except flood mAP, with the widest margin on
           the human axis. YOLO11l-seg (red) tracks the cluster on the
           per-class axes but falls inside it on precision, recall, and F1.
           Speed is not shown here; see Fig.~\ref{fig:efficiency}.}
  \label{fig:radar}
\end{figure}
Figure~\ref{fig:radar} extends the comparison to nine accuracy axes, such as precision, recall, F1, mask mAP@50, mask mAP@50-95, and the four per-class mask mAP@50-95 scores, and exposes the shape of each model's competence rather than a single scalar ranking. The RF-DETR-Seg-Medium envelope (purple) encloses the entire YOLO cluster on eight of the nine axes; the sole exception is the flood axis, where it retracts marginally inside the cluster at 78.6\% against 79.3\% for YOLOv8l-seg, confirming that its advantage is not uniform but concentrated in the classes that demand global context. The radial separation is widest along the human axis, where the purple envelope stands roughly twice as far from the centre as any YOLO polygon (51.3\% vs.\ 21.1--25.3\%), and remains pronounced on the vehicle and house axes; along the flood and mAP@50 axes, by contrast, all five polygons nearly coincide. Within the cluster itself, YOLOv8l-seg, YOLOv9e-seg, and YOLO26l-seg trace almost coincident outlines on every axis, whereas YOLO11l-seg (red) pulls visibly inward on the precision, recall, and F1 axes while remaining level with its peers on the four per-class axes, a shape that localizes its deficit to detection-threshold calibration rather than to mask quality. Since the radar plot is confined to accuracy, the speed dimension that offsets this deficit is treated separately in Section~\ref{sec:efficiency} and Figure~\ref{fig:efficiency}.

\subsubsection{Per-Class Performance}
\label{sec:perclass}

Three distinct performance patterns emerge across the four classes.

\paragraph{Human:}Among the four classes, this is the most challenging class because victims are small, may be partially submerged, occluded, or wearing dark clothing. RF-DETR-Seg-Medium scores 51.3\%, more than doubling the performance of the best YOLO model, YOLOv8l-seg\cite{sapkota2025ultralytics}, which achieves 25.3\%. The YOLO cluster expands only 4.2 pp (21.1--25.3\%), and notably, YOLO11l-seg\cite{khanam2024yolov11} is 21.1\%, despite its newer architecture, lags behind YOLOv8l-seg, suggesting the latter's training plan is better suited to small-instance detection on this dataset.

\paragraph{Vehicle:}RF-DETR-Seg-Medium gains 73.5\%, which outperforms the YOLO cluster (56.0--57.2\%) by
16--18 pp. Its higher-range self-attention provides global context that aids boundary visual representation for large objects with diverse geometries. Within the YOLO cluster, YOLOv8l-seg accounts for 57.2\%, leading narrowly over YOLO11l-seg (56.4\%), with the remaining two variants tied at 56.0\%.

\paragraph{Flood and House:}The flood class is the easiest for all architectures; the scores span only 78.0--79.3\% with 1.3 pp, indicating near-saturation at the current resolution. Interestingly, RF-DETR-Seg-Medium stands at 78.6\% and positions fourth in this class, above only YOLOv9e-seg\cite{wang2024yolov9} (78.0\%), which confirms that local texture cues available to convolutional models are sufficient here and that transformer global attention confers no advantage. House segmentation follows a similar pattern, with RF-DETR-Seg-Medium leading at 73.8\% by a wider margin than on flood (57.0--58.1\% for YOLO variants), reflecting the benefit of global context for structured, partially submerged buildings.

\subsubsection{Inference Efficiency and Deployment Trade-off}
\label{sec:efficiency}
 
\begin{figure*}[!t]
  \centering
  \includegraphics[width=\linewidth]{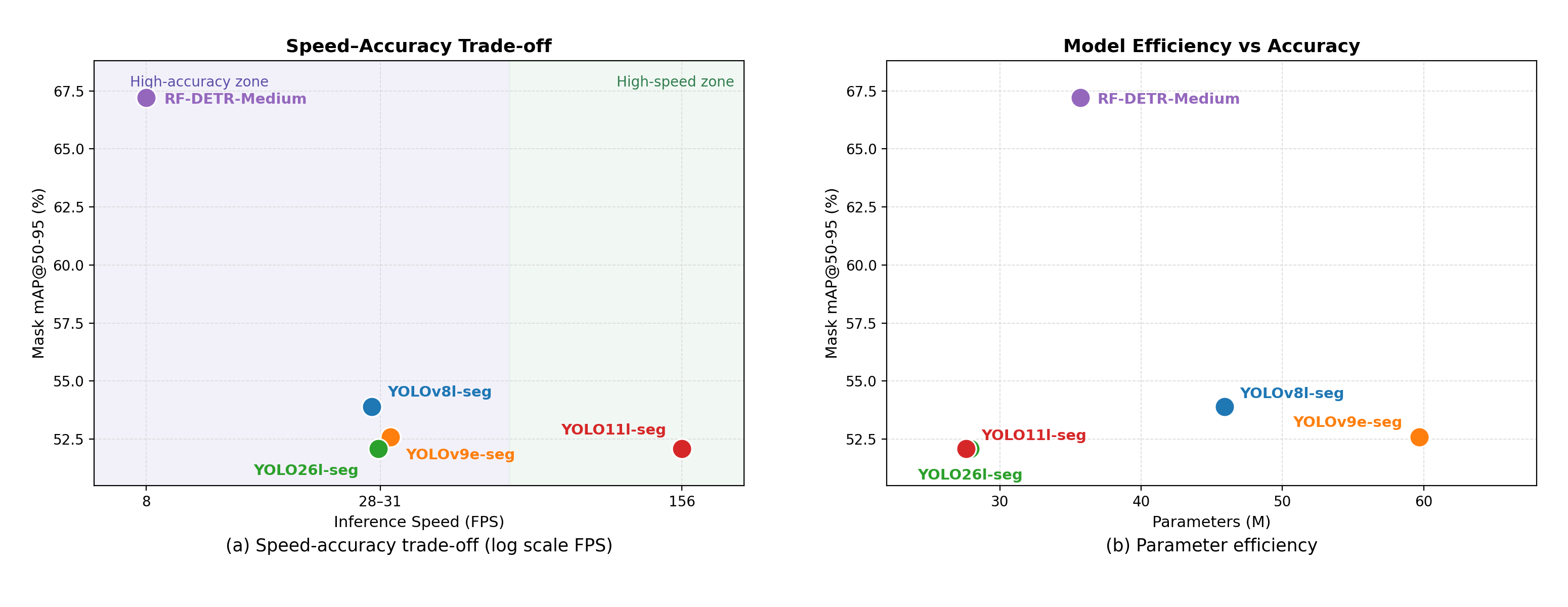}
  \caption{Speed--accuracy and parameter efficiency trade-offs across five segmentation models. (a)~RF-DETR-Seg-Medium achieves the highest mask mAP@50-95 (67.2\%) at 8~FPS, while YOLO11l-seg delivers real-time inference at 156~FPS with the most compact footprint (27.6M parameters); The remaining YOLO variants cluster at 28--31~FPS and 52.1--53.9\% mAP@50-95. (b)~RF-DETR-Seg-Medium attains superior accuracy despite fewer parameters (35.7M) than YOLOv9e-seg (59.7M, 52.6\%), demonstrating strong parameter efficiency.}
  \label{fig:efficiency}
\end{figure*}

YOLO11l-seg achieves 156 FPS with 6.4 ms/image, which is 5$\times$ faster than the other YOLO variants (28--31 FPS) and approximately 19$\times$ quicker than RF-DETR-Medium (8 FPS), while remaining the most compact model (27.6M parameters, 55.9 MB). RF-DETR-Seg-Medium, with only 35.7M parameters, achieves 67.2\% mAP@50-95, outperforming the larger YOLOv9e-seg (59.7M, 52.6\%) despite its higher inference latency of 121.4 ms. Figure~\ref{fig:efficiency} depicts the speed--accuracy trade-off across all models. In Figure 5(a), it plots mask mAP@50-95 against inference speed on a logarithmic FPS axis and partitions the five models into a high-accuracy zone occupied solely by RF-DETR-Seg-Medium (67.2\% at 8~FPS) and a high-speed zone occupied solely by YOLO11l-seg (52.1\% at 156~FPS), with the remaining three YOLO variants clustered in between at 28--31~FPS. Figure 5(b) replots the same accuracy against parameter count and shows that this trade-off is not merely a consequence of model size: RF-DETR-Seg-Medium sits highest on the accuracy axis with 35.7M parameters, well to the left of YOLOv9e-seg (59.7M), while YOLO11l-seg and YOLO26l-seg occupy the lower-left corner at roughly 28M. Read together, the two panels confirm that no single model dominates both axes, which is the empirical basis for the dual-regime deployment strategy adopted in Section~\ref{sec:discuss_deploy}.

\subsection{3D Reconstruction Performance}
\label{sec:3d}

\begin{figure*}[p]
  \centering
 \includegraphics[width=0.88\linewidth]{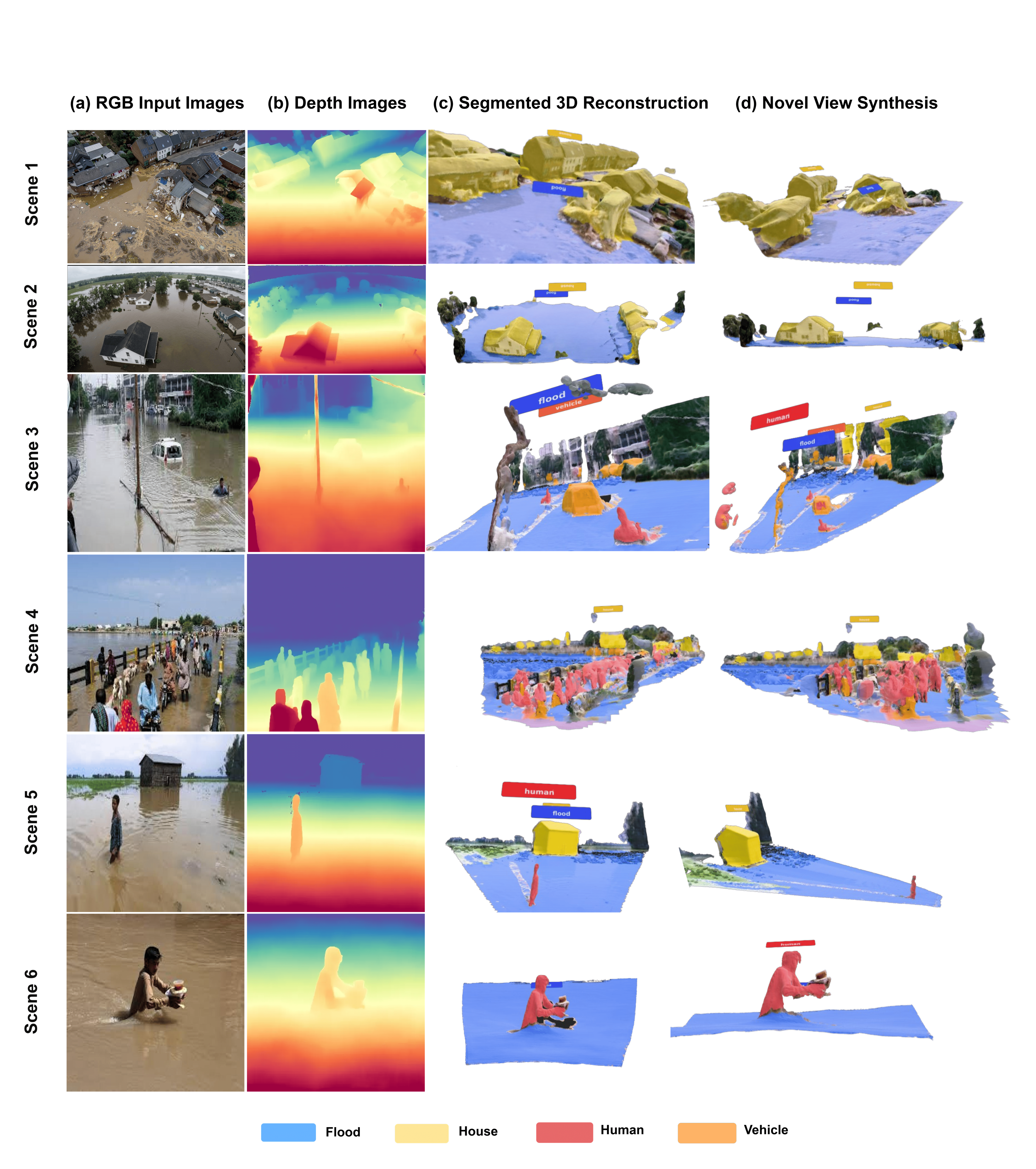}
  \caption{Qualitative evaluation of the segmented 3D reconstruction pipeline. (a) Input RGB image captured from a UAV aerial perspective, (b) semantically labeled dense point cloud with per-class colour encoding (flood = blue, house = yellow, human = red, vehicle = orange), (c) Poisson-reconstructed triangular mesh rendered from an alternative viewpoint to demonstrate geometric coherence, and (d) novel-view consistency. Relative height differentials between the inundated surface and emergent structures are clearly distinguishable across all representative scenes.}
  \label{fig:3D_image}
\end{figure*}

Figure~\ref{fig:3D_image} shows representative outputs of the segmented 3D reconstruction pipeline across scenes with varying degrees of inundation. The relative depth between the flooded surface and the partially submerged structures (rooftops, walls) is visually pronounced and consistent across scenes: flooded pixels are assigned near-zero relative height $h \approx 0$, while protruding structures exhibit clearly positive $h$ values, validating the ground-reference estimation. Novel-view synthesis by rotating the reconstructed scene confirms geometric coherence; features visible from the original viewpoint remain spatially consistent when viewed from alternative angles, demonstrating that the pipeline produces self-consistent 3D representations from a single RGB image. The reconstructed meshes are not photorealistic compared to photogrammetric multi-view approaches, as monocular depth values are
relative rather than metric. Nevertheless, the pairwise depth differentials $\Delta h_{\ell_1, \ell_2}$ between classes provide actionable relative submergence estimates sufficient for autonomous triage decisions, for example, identifying which rooftop is most exposed or which victim appears closest to the camera. This qualitative utility is the pipeline's primary goal and is consistently demonstrated across all test scenes.
\begin{table}[t]
\centering
\caption{Per-class instance counts produced for the scene of Fig.~\ref{fig:example_input}(a). The table details the number of instances for classes: House, Human, Vehicle, and the total count of 34.  The Three discrete object classes are additionally localized in 3D (Table~\ref{tab:coords}).}
\label{tab:counts2}
\renewcommand{\arraystretch}{1.15}
\begin{tabular}{lc}
\toprule
\textbf{Class} & \textbf{Count} \\
\midrule
House   & 8  \\
Human   & 22 \\
Vehicle & 4  \\
\midrule
\textbf{Total} & \textbf{34} \\
\bottomrule
\end{tabular}
\end{table}

\subsubsection{Targets Counting}
\label{sec:outputs}
 
Our pipeline first emits a per-scene target count, thereby converting segmentation into an immediate situational summary. The target counter reports the number of human, house, and vehicle instances $\{n_{\mathrm{human}}, n_{\mathrm{house}}, n_{\mathrm{vehicle}}\}$ passing the detection threshold, providing an immediate victim and asset-load estimate for the scene in Section~\ref{sec:count}. Because counting depends only on detection confidence and is independent of depth, this estimate is available before 3D reconstruction and can be streamed to the ground station as an early situational summary. Table~\ref{tab:counts2} presents this output for a representative flood scene. From a single aerial frame, the pipeline reports 22 human, 8 house, and 4 vehicle instances (34 detections in total).

\begin{figure*}[ht]
  \centering
  \includegraphics[width=0.7\textwidth]{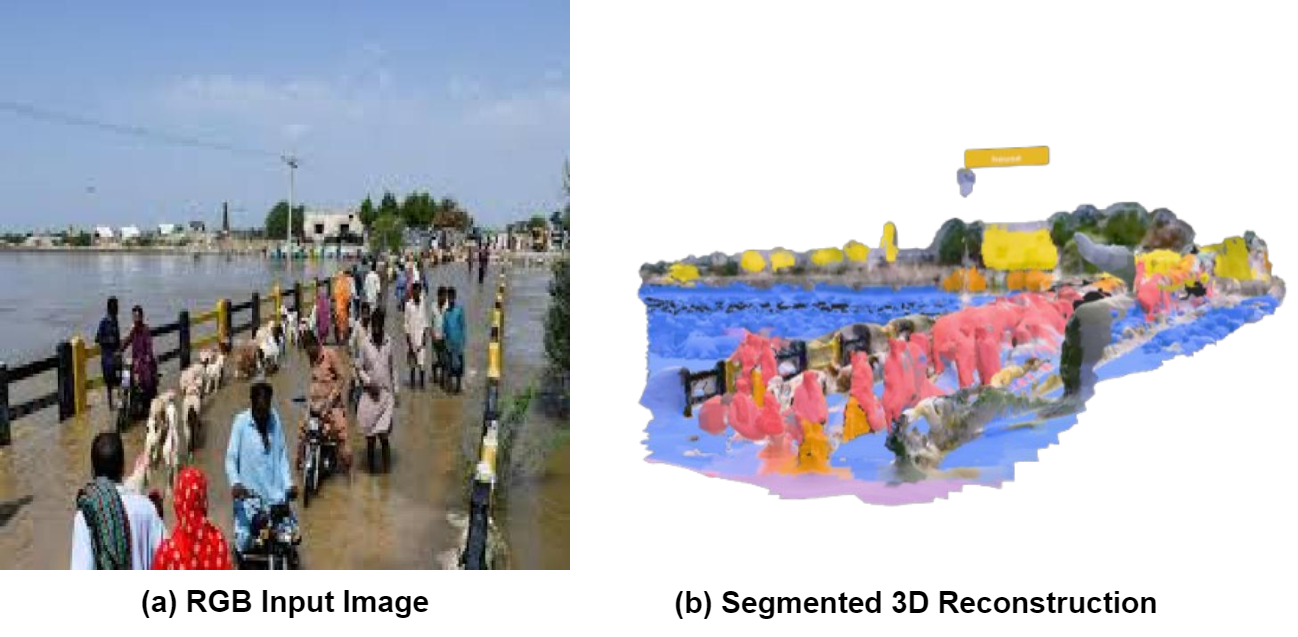}
  \caption{End-to-end output of the pipeline on a representative flood
 scene. \textbf{(a)}~The single RGB input image. \textbf{(b)}~The semantically segmented 3D reconstruction recovered from that input, with per-class colour encoding
 (flood = blue, house = yellow, human = red, vehicle = orange). The corresponding per-class instance counts and per-instance 3D geometric localization for this scene are reported in Table~\ref{tab:counts2} and Table~\ref{tab:coords}, respectively.}
\label{fig:example_input}
\end{figure*}

\subsubsection{Targets 3D Localization}
\label{sec:outputs_loc}
 
The pipeline localizes every detected instance of the three safety-critical classes in 3D. For each such instance, the pipeline computes a 3D centroid $\boldsymbol{\gamma}_i$, an axis-aligned bounding box of extent $\boldsymbol{\delta}_i$, and a camera-relative distance $\rho_i$ in Section~\ref{sec:loc3d}, expressed in the camera coordinate frame and exported alongside the labeled \texttt{.glb} scene and the per-class height statistics. On the representative scene, the pipeline localizes each of the 34 discrete objects in 3D. The recovered layout is directly interpretable: the human instances cluster at small depth ($z \approx 1.4$--$9$ in relative units), consistent with the crowd traversing the foreground causeway, whereas the house instances lie far from the camera ($z \approx 18$--$24$) in the background, and the highest-confidence victim (\texttt{human\_1}, $0.93$) is also the nearest ($z = 1.37$), precisely the instance an autonomous triage policy would surface first. The point-support column further exposes reliability: foreground victims are backed by thousands of points, whereas distant, partially occluded structures are supported by only a few hundred, providing a natural confidence proxy for downstream decisions. Because depth is relative, these coordinates are pseudo-metric and are used for ordering and comparison rather than absolute positioning; nonetheless, the per-instance separation in depth and lateral offset is sufficient to rank victims by proximity and to distinguish foreground casualties from background structures without any active depth sensor.

\begin{table}[t]
\centering
\caption{Representative per-instance 3D geometric localization for the three discrete classes in the scene of Fig.~\ref{fig:example_input} (excerpt of the 34 localized instances, ordered by detection confidence). Coordinates and sizes are in relative depth units (the same arbitrary scale as $\mathbf{D}$); \textit{Pts} is the number of back-projected points supporting the instance.}
\label{tab:coords}
\renewcommand{\arraystretch}{1.15}
\setlength{\tabcolsep}{3.5pt}
\resizebox{\columnwidth}{!}{%
\begin{tabular}{lcccr}
\toprule
\textbf{Instance} & \textbf{Conf.} & \textbf{Centroid $(x,y,z)$} & \textbf{Size $(w\times h\times d)$} & \textbf{Pts} \\
\midrule
\texttt{human\_1}   & 0.93 & $(-0.48,\,0.64,\,1.37)$    & $0.92\times0.74\times2.05$   & 6{,}561 \\
\texttt{human\_4}   & 0.87 & $(0.55,\,0.64,\,2.93)$     & $1.02\times0.93\times4.38$   & 3{,}976 \\
\texttt{human\_10}  & 0.81 & $(1.28,\,0.01,\,7.19)$     & $1.83\times0.91\times9.75$   & 488 \\
\texttt{vehicle\_1} & 0.81 & $(-0.04,\,1.04,\,1.99)$    & $0.31\times0.34\times0.63$   & 2{,}388 \\
\texttt{vehicle\_2} & 0.73 & $(0.17,\,0.32,\,2.66)$     & $0.23\times0.42\times0.35$   & 1{,}881 \\
\texttt{human\_15}  & 0.74 & $(5.41,\,-0.66,\,13.46)$   & $3.26\times1.38\times7.37$   & 246 \\
\texttt{house\_1}   & 0.77 & $(-7.76,\,-2.45,\,24.45)$  & $1.43\times0.93\times1.48$   & 187 \\
\texttt{house\_5}   & 0.66 & $(8.67,\,-1.77,\,18.32)$   & $4.35\times2.02\times8.61$   & 512 \\
\texttt{house\_6}   & 0.63 & $(-12.01,\,-2.12,\,24.27)$ & $1.72\times0.74\times1.91$   & 361 \\
\texttt{vehicle\_4} & 0.59 & $(4.98,\,-0.80,\,9.08)$    & $10.39\times1.56\times19.47$& 208 \\
\texttt{human\_21}  & 0.51 & $(-1.00,\,-1.60,\,24.14)$  & $0.24\times0.81\times0.47$   & 75 \\
\bottomrule
\end{tabular}%
}
\end{table}
 
Figure~\ref{fig:3D_image} shows these instances embedded in the reconstructed scenes: each target occupies a spatially coherent region whose centroid and extent track the object's position and size and remain consistent under novel-view synthesis, confirming that the localization is geometrically stable rather than a 2D artifact. Because the depth is relative, the reported coordinates and distances are pseudo-metric and are consumed comparatively, for example, ordering victims by ascending $\rho_i$ to surface the nearest person, or comparing instance centroids against the ground reference $d_{\mathrm{gnd}}$ to flag the most exposed rooftop. Instances whose pixels fall entirely within masked sky or low-confidence regions are still counted but reported with null geometry, keeping the count and the localizable subset mutually consistent. This per-instance output serves as the pipeline's bridge from semantic segmentation to autonomous prioritization, and it is generated without any additional sensing beyond the single input image.

\section{Discussion}
\label{sec:discuss}
The experimental findings reveal significant variations in segmentation accuracy, convergence behavior, and computational efficiency across the five examined models. This section analyses the architectural factors behind these patterns~\textit{(A--B)}, evaluates how the counting and 3D-localization stages convert segmentation into actionable targets~\textit {(C)}, derives practical deployment guidelines ~\textit{(D)}, and concludes by acknowledging a key limitation~\textit{(E)}.

\subsection{RF-DETR-Medium Outperforms on Mask Quality}
\label{sec:discuss_rfdetr}

RF-DETR-Medium's transformer model provides two structural advantages over convolutional YOLO models for this task:

\begin{enumerate}
  \item \textbf{Global self-attention:} Flood imagery often contains objects
    whose appearance depends heavily on the surrounding context; a person may
    be partially submerged, or a vehicle barely visible above the waterline.
    Self-attention layers enable the model to condition each pixel's segmentation on the entire image rather than a limited convolutional region receptive field, which is particularly beneficial for the small, context-dependent human class.

  \item \textbf{DINOv2~\cite{oquab2023dinov2} pre-training:} The backbone was pre-trained via self-supervised learning on diverse internet imagery, yielding rich and generalizable representations. Fine-tuning on the flood dataset allows these features to adapt effectively to the target domain, accounting for the large human-class gain, which is 51.3\% vs.\ 21.1--25.3\% for YOLO variants.
\end{enumerate}
The selection of RF-DETR-Seg-Medium as the primary segmentation backbone in our proposed framework is explained by these two properties: it yields the most accurate instance masks across the most critical classes for SAR decision-making, such as a human and a vehicle, which directly determines the quality of the downstream 3D semantic reconstruction and relative height statistics. Simultaneously, the segmentation stage is designed as a modular component, and depending on the operational decision, any of the evaluated models can be exchanged. As a result, from real-time onboard inference using YOLO11l-seg, the framework can be operated across the full latency spectrum, to balanced ground-station processing through the medium-level YOLO variants, and high-precision post-mission analysis that uses RF-DETR-Seg-Medium, without making any changes to the pipeline.

\subsection{YOLO11l-seg: Speed at Competitive Flood-Class Accuracy}
\label{sec:discuss_yolo11}

YOLO11l-seg depicts a significant architectural advancement within the YOLO family. Its redesigned C3k2 blocks and reduced feature pyramid provide 156 FPS throughput, which is 19$\times$ faster than RF-DETR-Seg-Medium and 5$\times$ quicker than the other YOLO models. However, it has the lowest overall mAP@50-95 among the YOLO clusters, around 52.1\%, which is the same as YOLO26l-seg\cite{sapkota2025yolo26}. Specifically, on the flood class, it scores second, at 79.0\%, and demonstrates effective large-region segmentation despite its compact parameter count. The precision is weaker, at 87.3\%, and the recall is 80.6\%, which is compared to other YOLO models such as YOLOv8-Seg, YOLOv9-Seg, and YOLO26-Seg, indicating that further calibration of the detection threshold is needed, and domain-specific augmentation, especially for the small human class, would improve performance. All five models converge very closely on the flood class (78.0-79.3\%, a difference of only 1.3 pp), which points to near-saturation at the current image resolution. Flooded areas are large, smooth, and spectrally distinct from dry land, making them the easiest classes for both convolutional network and vision-transformer-based architectures. From the negligible differences between the models, we can understand that further improvement in this class will require high-resolution imagery or multi-temporal image analysis rather than architectural changes.

\subsection{Counting and 3D Localization}
\label{sec:discuss_triage}
 
The segmentation metrics of Section~\ref{sec:seg2} are especially a means to an operational end: an autonomous SAR drone must decide where to look and whom to reach first. The computation and 3D-localization stages transform the per-pixel masks into exactly the two quantities that are needed for such decisions: how many targets are present, and where each object is located relative to the camera. This leads to two consequences. First, since both products are computed downstream of the instance mask, their reliability in safety-critical classes is limited by the quality of the segmentation; this is why the huge advantage of RF-DETR-Seg-Medium in the human class at 51.3\% vs. 21.1-25.3\%, in Section~\ref{sec:perclass}, it becomes disproportionately important, as an unidentified victim is missing from both the count and location sets, whereas a simple flood mask has little impact on triage. Second, the relative (non-metric) depth of the pipeline limits how these outputs can be used: the counts are precise, but the centroids and distances are pseudo-metric and therefore support ordering and comparison, which is the closest prey or the most exposed structure, rather than absolute positions. This distinction directly motivates the metric-anchoring approach that is mentioned in section~\ref{sec:discuss_limit}, where scattered GPS-altitude or atmospheric pressure signals can elevate the relative $\rho_i$ to an absolute distance limit for path planning. It is particularly noteworthy that the count depends only on the reliability of the detection and is available before back-projection, so that a rough estimate of the number of victims can be streamed to the ground station within the segmentation latency, where the full 3D position is determined for each instance once the scene is reconstructed. Together, these two stages allow the same modular pipeline to act as both a fast prioritization counter and a location-aware classifier, depending on the operational level chosen as shown in Section~\ref{sec:discuss_deploy}.

\subsection{Practical Deployment}
\label{sec:discuss_deploy}
As explained in Section~\ref{sec:efficiency}, three distinct operational regimes that are suited to different stages of an
autonomous aerial SAR mission and observed the speed--accuracy trade-off:

\begin{itemize}
  \item \textbf{Drone-onboard real-time processing ($<$10 ms latency):}
    Only YOLO11l-seg satisfies this constraint at 6.4 ms with 156 FPS, along with a compact footprint of 27.6M parameters and 55.9 MB, which is suitable for memory-constrained edge hardware aboard the UAV.

  \item \textbf{Ground control station processing ($<$40 ms latency):}
    YOLOv8l-seg, YOLOv9e-seg, and YOLO26l-seg all justify this constraint at 28--31 FPS. Any of these models can provide segmentation masks to the pipeline at this latency level.

  \item \textbf{Post-mission precision analysis (latency unconstrained):}
    All five models are usable; the appropriate choice depends on the accuracy requirements of the specific analysis task. RF-DETR-Seg-Medium provides the highest mask quality, which accounts for 67.2\% mAP@50-95 at a latency of 121.4 milliseconds, while the YOLO variants supply a balance between accuracy and speed at 28-156 FPS.
\end{itemize}

In practice, these layers are combined into two operational systems designed for our framework. For the real-time on-board system, YOLO11l-seg is used with medium mask precision that stands at 52.1\% mAP@50-95 and real-time throughput (156 FPS), whereas for offline post-mission analysis, RF-DETR-Seg-Medium is used with very high precision at 67.2\% mAP@50-95, as latency is no longer a constraint. The same downstream pipeline for depth estimation, back-projection, target counting, per-instance 3D localization, and mesh export is used for both systems, so switching between them only requires changing the segmentation model.

\subsection{Limitation: Depth Validation on Flood-Domain Data}
\label{sec:discuss_limit}

Since, to the best of the authors' knowledge, no pixel-level depth-annotated dataset exists for aerial flood scenes, this study relies on the benchmark results reported in the DA3 source paper~\cite{lin2025depth} which are shown in Table~\ref{tab:da3_depth} as evidence that DA3 is expected to outperform other state-of-the-art monocular depth estimation techniques~\cite{bhoi2019monocular}. Experimental verification of the effectiveness of depth estimation, especially on aerial flood imagery, is impossible until such annotated datasets become available, and is therefore acknowledged as a limitation of this paper.

\section{Conclusions}
\label{sec:conclusion}

This paper introduced a monocular vision-based framework for flood depth assessment and semantic scene understanding in autonomous aerial SAR operations. By combining Depth Anything V3 (DA3) for single-image monocular depth estimation with RF-DETR-Seg-Medium for instance segmentation, the proposed pipeline generates semantically labeled 3D point clouds and surface meshes from a single RGB image, without requiring LiDAR, stereo cameras, or external calibration. This directly addresses the payload-performance trade-off that has previously forced UAV engineers to choose between extended operational duration and 3D situational awareness. The framework was trained on a unified corpus of 5,027 images assembled from six domain-specific datasets covering four operationally critical classes: flood, human, vehicle, and house. A systematic comparison of five segmentation architectures demonstrated that RF-DETR-Seg-Medium achieves superior overall mask quality (mAP@50-95: 67.2\%) and decisively leads on the human class (51.3\%), the most safety-critical category in disaster response, more than doubling the performance of the best YOLO variant. For resource-constrained onboard deployment, YOLO11l-seg offers a compelling alternative at 156 FPS with a 55.9~MB footprint, satisfying real-time edge inference constraints aboard the UAV. Because the segmentation stage is a modular, interchangeable component, the same pipeline operates in two regimes without any change to its downstream stages: real-time onboard mapping at moderate precision with YOLO11l-seg for immediate SAR classification, and offline mapping at very high precision with RF-DETR-Seg-Medium for detailed post-mission analysis. Beyond segmentation, the pipeline converts its masks into two structured category products for the three discrete, safety-critical classes (human, house, and vehicle): per-scene instance counts and per-instance 3D geometric coordinates (centroid, bounding-box extent, and camera-relative distance), while the flood class is treated as a continuous inundated region and excluded from this stage. Together with the per-class relative height differentials, whose qualitative validity across diverse flood scenes confirms their utility for actionable submergence estimation, these outputs provide an autonomous platform with a directly usable basis for victim and asset prioritization from a single RGB image.

\section{Future Work}
\label{sec:FW}
Several promising directions remain for future work. First, empirical validation of depth estimation performance on pixel-level depth-annotated aerial flood imagery remains an open problem; the construction of such a benchmark dataset would enable quantitative evaluation of the depth estimation stage and facilitate fine-tuning of DA3 for the aerial flood domain. Second, the current framework produces relative rather than metric depth values, so the reported 3D coordinates and distances are pseudo-metric; integrating sparse metric anchors from GPS altitude or barometric sensors could upgrade them into absolute flood levels and standoff distances, substantially increasing operational utility. Third, extending the pipeline to multi-frame video sequences would allow temporal consistency enforcement and scene accumulation across drone passes, improving reconstruction completeness over large affected areas. Fourth, the modular segmentation stage could be extended to additional SAR-relevant classes, such as roads, vegetation, and stranded watercraft, broadening the framework's prioritization capability. Finally, end-to-end deployment and field validation aboard a physical UAV platform in a realistic flood scenario remains an important step toward operational readiness.

\bibliographystyle{IEEEtran}
\bibliography{templateArxiv}

@article{bhoi2019monocular,
  title={Monocular depth estimation: A survey},
  author={Bhoi, Amlaan},
  journal={arXiv preprint arXiv:1901.09402},
  year={2019}
}

@article{lin2025depth,
  title={Depth anything 3: Recovering the visual space from any views},
  author={Lin, Haotong and Chen, Sili and Liew, Junhao and Chen, Donny Y and Li, Zhenyu and Shi, Guang and Feng, Jiashi and Kang, Bingyi},
  journal={arXiv preprint arXiv:2511.10647},
  year={2025}
}

@misc{undrr_floods_2025,
  author       = {{United Nations Office for Disaster Risk Reduction (UNDRR)}},
  title        = {Floods},
  year         = {2025},
  url          = {https://www.undrr.org/gar/gar2025/hazard-exploration/floods},
  note         = {Global Assessment Report 2025, Hazard Exploration},
  urldate      = {2026-04-11}
}

@article{singh2013flood,
  title={Flood events, fatalities and damages in India from 1978 to 2006},
  author={Singh, Omvir and Kumar, Manish},
  journal={Natural hazards},
  volume={69},
  number={3},
  pages={1815--1834},
  year={2013},
  publisher={Springer}
}

@article{hamidifar2023spatiotemporal,
  title={Spatiotemporal variations of riverine flood fatalities: 70 years global to regional perspective},
  author={Hamidifar, Hossein and Nones, Michael},
  journal={River},
  volume={2},
  number={2},
  pages={222--238},
  year={2023},
  publisher={Wiley Online Library}
}

@inproceedings{gaur2023uav,
  title={{UAV} based human detection for search and rescue operations in flood},
  author={Gaur, Samta and Kumar, J Sathish},
  booktitle={2023 10th IEEE Uttar Pradesh Section International Conference on Electrical, Electronics and Computer Engineering (UPCON)},
  volume={10},
  pages={1038--1043},
  year={2023},
  organization={IEEE}
}

@article{nehete2024object,
  title={Object Detection and Classification in Human Rescue Operations: Deep Learning Strategies for Flooded Environments.},
  author={Nehete, Pallavi U and Dharrao, Deepak S and Pise, Priya and Bongale, Anupkumar},
  journal={International Journal of Safety \& Security Engineering},
  volume={14},
  number={2},
  year={2024}
}

@inproceedings{kumar2024utilizing,
  title={Utilizing {AI}-powered Drones for Efficient Flood Rescue Operations},
  author={Kumar, M Jaswanth and Bitra, Dhanush and Titus, Rohan and Jazz, Dill and Kiliroor, Cinu C},
  booktitle={2024 3rd International Conference on Automation, Computing and Renewable Systems (ICACRS)},
  pages={957--964},
  year={2024},
  organization={IEEE}
}

@article{lyu2023unmanned,
  title={Unmanned aerial vehicles for search and rescue: A survey},
  author={Lyu, Mingyang and Zhao, Yibo and Huang, Chao and Huang, Hailong},
  journal={Remote Sensing},
  volume={15},
  number={13},
  pages={3266},
  year={2023},
  publisher={MDPI}
}

@inproceedings{lee2016drone,
  title={Drone-assisted disaster management: Finding victims via infrared camera and lidar sensor fusion},
  author={Lee, Seoungjun and Har, Dongsoo and Kum, Dongsuk},
  booktitle={2016 3rd asia-pacific world congress on computer science and engineering (APWC on CSE)},
  pages={84--89},
  year={2016},
  organization={IEEE}
}

@article{roman2025uav,
  title={{UAV} imagery in natural disasters: Real-time damage assessment of flash flooding events},
  author={Rom{\'a}n, Alejandro and Tovar-S{\'a}nchez, Antonio and Larrad, Marcos and Rubiano-S{\'a}nchez, Francisco Jos{\'e} and Zafra, Jos{\'e} Manuel and Pi{\~n}eiro, Rafael and Castillo, {\'A}ngel and L{\'o}pez, F{\'e}lix Antonio and Vela, Ana Luc{\'\i}a and Allende, Ana and others},
  journal={Ecological Informatics},
  pages={103433},
  year={2025},
  publisher={Elsevier}
}

@article{munawar2021application,
  title={Application of deep learning on {UAV}-based aerial images for flood detection},
  author={Munawar, Hafiz Suliman and Ullah, Fahim and Qayyum, Siddra and Heravi, Amirhossein},
  journal={Smart Cities},
  volume={4},
  number={3},
  pages={1220--1242},
  year={2021},
  publisher={MDPI}
}

@article{hernandez2022flood,
  title={Flood detection using real-time image segmentation from unmanned aerial vehicles on edge-computing platform},
  author={Hern{\'a}ndez, Daniel and Cecilia, Jos{\'e} M and Cano, Juan-Carlos and Calafate, Carlos T},
  journal={remote Sensing},
  volume={14},
  number={1},
  pages={223},
  year={2022},
  publisher={MDPI}
}

@inproceedings{illahi2022development,
  title={A Development of an autonomous Unmanned Aerial Vehicle ({UAV}) that can locate and map people in flooded areas using image processing and GPS technology},
  author={Illahi, Ana Antoniette C and Kitane, Christoph S and Lee, Inicca C and Minguez, Elijah R and Se{\~n}ires, Juan P},
  booktitle={2022 IEEE 14th International Conference on Humanoid, Nanotechnology, Information Technology, Communication and Control, Environment, and Management (HNICEM)},
  pages={1--5},
  year={2022},
  organization={IEEE}
}

@inproceedings{cheong2023infrared,
  title={Infrared image-based remote target detection for maritime rescue utilizing a deep learning network and data augmentation},
  author={Cheong, Sung-Jin and Lim, Yoon-Seop and Jung, Won-Ho and Park, Yong-Hwa},
  booktitle={AI and Optical Data Sciences IV},
  volume={12438},
  pages={154--162},
  year={2023},
  organization={SPIE}
}

@article{jan2022real,
  title={Real-time flood monitoring with computer vision through edge computing-based Internet of Things},
  author={Jan, Obaid Rafiq and Jo, Hudyjaya Siswoyo and Jo, Riady Siswoyo and Kua, Jonathan},
  journal={Future Internet},
  volume={14},
  number={11},
  pages={308},
  year={2022},
  publisher={MDPI}
}

@inproceedings{mulcahy2022aerial,
  title={Aerial object detection for water-based search \& rescue},
  author={Mulcahy, Eoghan and Van de Ven, Pepijn and Nelson, John},
  booktitle={Irish Conference on Artificial Intelligence and Cognitive Science},
  pages={344--354},
  year={2022},
  organization={Springer}
}

@article{zafar2021distributed,
  title={A distributed framework of autonomous drones for planning and execution of relief operations during flood situations.},
  author={Zafar, Zobia and Awais, Muhammad and Jaleel, Abdul and Majeed, Fiaz},
  journal={Int. Arab J. Inf. Technol.},
  volume={18},
  number={1},
  pages={16--24},
  year={2021}
}

@article{cruz2021autonomous,
  title={Autonomous thermal vision robotic system for victims recognition in search and rescue missions},
  author={Cruz Ulloa, Christyan and Prieto S{\'a}nchez, Guillermo and Barrientos, Antonio and Del Cerro, Jaime},
  journal={Sensors},
  volume={21},
  number={21},
  pages={7346},
  year={2021},
  publisher={MDPI}
}

@article{pathan2020iot,
  title={An {IoT} and {AI} based flood monitoring and rescue system},
  author={Pathan, Abdul I and Kulkarni, Ms Aishwarya P and Gaikwad, Ms Nikita L and Powar, Ms Prajakta M and Surve, Anil R},
  journal={Int. J. Eng. Tech. Res},
  volume={9},
  number={9},
  pages={564--567},
  year={2020}
}

@inproceedings{sinha2024flood,
  title={Flood image segmentation of {UAV} aerial images using deep learning},
  author={Sinha, Rajesh Kumar and Kushwaha, Mohit and Choudhary, Jaytrilok and Singh, Dhirendra Pratap and Pandey, Manish},
  booktitle={2024 IEEE International Students' Conference on Electrical, Electronics and Computer Science (SCEECS)},
  pages={1--6},
  year={2024},
  organization={IEEE}
}

@inproceedings{fawakherji2024multi,
  title={Multi-Head Encoder-Decoder Deep Learning Architecture for Flood Segmentation and Mapping Through Multi-Sensor Data Fusion},
  author={Fawakherji, Mulham and Hashemi-Beni, Leila},
  booktitle={IGARSS 2024-2024 IEEE International Geoscience and Remote Sensing Symposium},
  pages={1191--1195},
  year={2024},
  organization={IEEE}
}

@article{gebrehiwot2020method,
  title={A method to generate flood maps in {3D} using {DEM} and deep learning},
  author={Gebrehiwot, Asmamaw and Hashemi-Beni, Leila},
  journal={The International Archives of the Photogrammetry, Remote Sensing and Spatial Information Sciences},
  volume={44},
  pages={25--28},
  year={2020},
  publisher={Copernicus GmbH}
}

@inproceedings{mathew2025flood,
  title={Flood Water Level Classification from {UAV} Images Using Vision Transformer},
  author={Mathew, Jeff Emerson and Sharafudheen, Mohammed Minan and Mahapatra, Ansuman and others},
  booktitle={2025 International Conference on Advancements in Smart, Secure and Intelligent Computing (ASSIC)},
  pages={1--5},
  year={2025},
  organization={IEEE}
}

@article{gebrehiwot2019deep,
  title={Deep convolutional neural network for flood extent mapping using unmanned aerial vehicles data},
  author={Gebrehiwot, Asmamaw and Hashemi-Beni, Leila and Thompson, Gary and Kordjamshidi, Parisa and Langan, Thomas E},
  journal={Sensors},
  volume={19},
  number={7},
  pages={1486},
  year={2019},
  publisher={MDPI}
}

@article{yang2024developing,
  title={Developing a flood image detection model using deep learning algorithms},
  author={Yang, Cheng-Lin},
  journal={European Geosciences Union General Assembly 2024 (EGU24)},
  pages={3747},
  year={2024}
}

@inproceedings{popescu2018flooded,
  title={Flooded area segmentation from {UAV} images based on generative adversarial networks},
  author={Popescu, Dan and Ichim, Loretta and Stoican, Florin},
  booktitle={2018 15th International Conference on Control, Automation, Robotics and Vision (ICARCV)},
  pages={1361--1366},
  year={2018},
  organization={IEEE}
}

@inproceedings{hussain2024flood,
  title={Flood detection using deep learning methods from visual images},
  author={Hussain, Akhtar and Latif, Ghazanfar and Alghazo, Jaafar and Kim, Eunjin},
  booktitle={AIP conference proceedings},
  volume={3034},
  number={1},
  pages={030004},
  year={2024},
  organization={AIP Publishing LLC}
}

@misc{rf-detr,
    title={{RF-DETR}: Neural Architecture Search for Real-Time Detection Transformers},
    author={Isaac Robinson and Peter Robicheaux and Matvei Popov and Deva Ramanan and Neehar Peri},
    year={2025},
    eprint={2511.09554},
    archivePrefix={arXiv},
    primaryClass={cs.CV},
    url={https://arxiv.org/abs/2511.09554},
}

@article{sapkota2025ultralytics,
  title={Ultralytics {YOLO} evolution: An overview of {YOLO26, YOLO11, YOLOv8 and YOLOv5} object detectors for computer vision and pattern recognition},
  author={Sapkota, Ranjan and Karkee, Manoj},
  journal={arXiv preprint arXiv:2510.09653},
  year={2025}
}

@inproceedings{wang2024yolov9,
  title={Yolov9: Learning what you want to learn using programmable gradient information},
  author={Wang, Chien-Yao and Yeh, I-Hau and Mark Liao, Hong-Yuan},
  booktitle={European conference on computer vision},
  pages={1--21},
  year={2024},
  organization={Springer}
}

@article{khanam2024yolov11,
  title={Yolov11: An overview of the key architectural enhancements},
  author={Khanam, Rahima and Hussain, Muhammad},
  journal={arXiv preprint arXiv:2410.17725},
  year={2024}
}

@article{sapkota2025yolo26,
  title={YOLO26: key architectural enhancements and performance benchmarking for real-time object detection},
  author={Sapkota, Ranjan and Cheppally, Rahul Harsha and Sharda, Ajay and Karkee, Manoj},
  journal={arXiv preprint arXiv:2509.25164},
  year={2025}
}

@article{oquab2023dinov2,
  title={Dinov2: Learning robust visual features without supervision},
  author={Oquab, Maxime and Darcet, Timoth{\'e}e and Moutakanni, Th{\'e}o and Vo, Huy and Szafraniec, Marc and Khalidov, Vasil and Fernandez, Pierre and Haziza, Daniel and Massa, Francisco and El-Nouby, Alaaeldin and others},
  journal={arXiv preprint arXiv:2304.07193},
  year={2023}
}

@misc{ vehicle-segmentation-7picx_dataset,
  title = { vehicle-segmentation Dataset },
  type = { Open Source Dataset },
  author = { zibot },
  howpublished = { \url{ https://universe.roboflow.com/zibot/vehicle-segmentation-7picx } },
  url = { https://universe.roboflow.com/zibot/vehicle-segmentation-7picx },
  journal = { Roboflow Universe },
  publisher = { Roboflow },
  year = { 2025 },
  month = { jan },
  note = { visited on 2026-08-26 },
}

@misc{ person-ayyjk_dataset,
  title = {Person Dataset },
  type = { Open Source Dataset },
  author = { SPICER },
  howpublished = { \url{ https://universe.roboflow.com/spicer-gitoc/person-ayyjk } },
  url = { https://universe.roboflow.com/spicer-gitoc/person-ayyjk },
  journal = { Roboflow Universe },
  publisher = { Roboflow },
  year = { 2024 },
  month = { jun },
  note = { visited on 2026-08-26 },
}

@misc{ human-segmentation-from-crowd_dataset,
  title = { Human segmentation from Crowd Dataset},
  type = { Open Source Dataset },
  author = { ICRL lab },
  howpublished = { \url{ https://universe.roboflow.com/icrl-lab/human-segmentation-from-crowd } },
  url = { https://universe.roboflow.com/icrl-lab/human-segmentation-from-crowd },
  journal = { Roboflow Universe },
  publisher = { Roboflow },
  year = { 2023 },
  month = { aug },
  note = { visited on 2026-08-26},
}

@misc{ flood-detection-zcluw_dataset,
  title = {Flood detection Dataset },
  type = { Open Source Dataset },
  author = { abcxyz },
  howpublished = { \url{ https://universe.roboflow.com/abcxyz-j0s0m/flood-detection-zcluw } },
  url = { https://universe.roboflow.com/abcxyz-j0s0m/flood-detection-zcluw },
  journal = { Roboflow Universe },
  publisher = { Roboflow },
  year = { 2024 },
  month = { feb },
  note = { visited on 2026-08-26},
}

@misc{ flood-4qmlk_dataset,
  title = { Flood Dataset },
  type = { Open Source Dataset },
  author = { CiB AI },
  howpublished = { \url{ https://universe.roboflow.com/cib-ai/flood-4qmlk } },
  url = { https://universe.roboflow.com/cib-ai/flood-4qmlk },
  journal = { Roboflow Universe },
  publisher = { Roboflow },
  year = { 2024 },
  month = { nov },
  note = { visited on 2026-08-26},
}

@misc{ flood-4oe1x_dataset,
  title = { Flood Dataset },
  type = { Open Source Dataset },
  author = { Long Nguyen Hoang },
  howpublished = { \url{ https://universe.roboflow.com/long-nguyen-hoang-9ecmq/flood-4oe1x } },
  url = { https://universe.roboflow.com/long-nguyen-hoang-9ecmq/flood-4oe1x },
  journal = { Roboflow Universe },
  publisher = { Roboflow },
  year = { 2024 },
  month = { feb },
  note = { visited on 2026-08-26 },
}

@inproceedings{kazhdan2006poisson,
  title={Poisson surface reconstruction},
  author={Kazhdan, Michael and Bolitho, Matthew and Hoppe, Hugues},
  booktitle={Proceedings of the fourth Eurographics symposium on Geometry processing},
  volume={7},
  number={4},
  year={2006}
}
\end{document}